\documentclass[letterpaper]{article}
\usepackage{aaai2027}
\nocopyright
\usepackage[hyphens]{url}
\usepackage{graphicx}
\usepackage{natbib}
\usepackage{caption}
\usepackage{booktabs}
\usepackage{amsmath}
\usepackage{amsfonts}
\usepackage{multirow}
\newcommand{\cls}{\texttt{<cls>}}
\title{Toxic Relationships: Probing Toxicity-Associated Representations in Protein Language Models}
\author{Edric Castel C. Hao\textsuperscript{1}\footnote{Lead author.}, Rez Samantha Z. Floresca\textsuperscript{2}, Rowell Herrera\textsuperscript{3}}
\affiliations{\textsuperscript{1}Analog Devices, Inc.\\
\textsuperscript{2}Ateneo de Manila University\\
\textsuperscript{3}De La Salle University\\
edriccastel.hao@analog.com, rez.samantha.floresca@student.ateneo.edu, rowell\_herrera@dlsu.edu.ph}
\begin{document}

\maketitle

\begin{abstract}
Representation-level probes are a candidate complement to similarity-based biosecurity screening of protein sequences, for example as monitors in agentic protein-design workflows, and deploying such a monitor requires evidence that its flags track harm rather than ordinary functional or compositional signal. We test this requirement on ESM-2 (8M to 650M parameters) with three harm-related tasks (pore-forming toxins, virulence factors, and peptide toxicity) and six non-harm controls, including a signal-peptide task with the N-terminal shortcut removed. All tasks use cluster-bootstrap intervals and parameter-free mass-mean directions, splits are homology-aware (peptide toxicity is evaluated on both the benchmark's official partition and a homology-aware re-split), and the fine-tuned harm tasks use five seeds at every size. Harm labels are linearly readable (pretrained mass-mean AUROC 0.70 to 0.96), and composition baselines come within 0.05 AUROC of the pretrained mass-mean probe on virulence and peptide toxicity. In addition, a ProteinMPNN design set is flagged at 79\% to 100\% while residue-shuffled copies are flagged at 57\% to 98\%. The three harm tasks are no more similar to one another than arbitrary triples of the nine tasks (exact permutation test over 84 triples, 5 of 324 layer and estimator combinations reach $p\leq0.05$). Among 72 signed zero-shot transfer pairs per model, only signal-peptide-related control pairs survive Holm correction, and no harm-to-harm pair does, and removing a fine-tuned harm classifier's own probe direction at an intermediate layer lowers its AUROC by less than 0.01. To our knowledge, this is the first validation of harm probes in a protein language model against a panel of non-harm controls. We find no evidence of a shared harm direction and conclude that probe accuracy alone does not support deploying a probe as a harm-specific monitor.
\end{abstract}

\section{Introduction}

Protein design is increasingly carried out by agentic workflows in which language models, structure predictors, and sequence generators are called in closed loops, and such workflows may lower the expertise needed to optimize harmful proteins \citep{wang2026without}. Screening of protein synthesis orders relies on similarity to known sequences of concern \citep{wittmann2025strengthening}, and probes on the internal representations of protein language models (PLMs) are a candidate complement for sequences that similarity search misses, for example as a monitor on candidate sequences in a design loop. Such a monitor can be deployed responsibly only if its flags reflect harm, remain stable across model sizes and training seeds, and do not depend on composition alone. PLMs learn representations from large collections of amino acid sequences, and these representations support structure and function prediction \citep{rives2021biological,lin2023esm2,xiao2025protein}, fitness-landscape modeling \citep{meier2021zeroshot,chen2023learning}, and sequence design \citep{madani2023progen,ruffolo2024designing}. However, the same capabilities can also be used in harmful ways. Open-source protein design tools can produce variants of proteins of concern that evade the homology-based screening used by synthesis providers \citep{wittmann2025strengthening}. Red-teaming has jailbroken state-of-the-art protein foundation models, with attack success rates reaching 70\% on ESM3 \citep{fan2025safeprotein}. Developing safeguards that target relevant capabilities without unnecessarily restricting benign uses requires a clearer account of how these properties are represented in PLMs.

Existing mitigations focus on training data or model weights, including filtering harmful sequences from pretraining data \citep{chen2025enhancing} and unlearning after training \citep{lucki2025adversarial}. Evidence from genomic models raises questions about how durable these interventions are. In Evo~2, excluded knowledge was rapidly recovered through fine-tuning, while simple linear probes elicited dual-use signals already present in the pretrained representations \citep{wei2025best}. Related results have been reported for protein language models. \citet{wadhwa2026toxin} found that BLAST detected none of 643 ProteinMPNN-redesigned toxins, whereas a linear probe trained on frozen ESM-2 650M embeddings detected 93.9\% of a 534-sequence test subset. They traced this signal to a layer-32 bottleneck and 50 sparse-autoencoder features. Viral identity is also nearly linearly separable in ESM-family embeddings \citep{bigot2026viral}. Together, these findings show that harm-related information can remain accessible in model representations even when sequence-level screening fails, which suggests that monitoring those representations may complement sequence screening.

A successful linear probe alone does not establish that a representation contains a distinct signal for harm, or that a model uses that signal to make decisions. First, probe performance may reflect correlations with broader sequence properties, such as amino acid composition, membrane association, secretion, or a dominant ``nativeness'' axis in the embedding space \citep{bigot2026viral}. Control tasks are a standard way to test for this possibility \citep{hewitt2019control}, but, to our knowledge, previous studies of harm-related representations in biological models have not included one. A single control can itself be a weak reference, because a task that is solved by a short sequence segment may dominate the geometry. Second, information that can be decoded need not be used by the model \citep{belinkov2022probing,elazar2021amnesic}. Causal interventions on toxicity directions in PLMs remain limited. \citet{burda2026inference} study inference-time toxicity mitigation in a single autoregressive PLM and find that activation-based steering gives symmetric toxicity reductions under addition and ablation alongside degraded sequence quality. Third, the relationship between model size and the linear accessibility of harm labels is uncharacterized against non-harm controls and across fine-tuning seeds.

We investigate these questions using ESM-2 \citep{lin2023esm2} models ranging from 8M to 650M parameters. We evaluate three harm-related tasks (pore-forming toxins, virulence factors, and peptide toxicity) and a panel of six non-harm controls, four of which are matched to the harm tasks by biological role. Splits are homology-aware with a leakage audit (peptide toxicity is evaluated on both the benchmark's official partition and a homology-aware re-split), and the probing, geometry, and transfer analyses are applied identically to the harm tasks and the controls. The harm-specificity hypothesis predicts that the three harm directions are more similar to one another than the directions of an arbitrary triple of the nine tasks. We use parameter-free mass-mean probes \citep{marks2023geometry} together with whitened, nuisance-residualized, and logistic-regression direction estimators to keep the conclusions independent of one definition of a direction.

We provide a validation protocol with one test for each of these three requirements and apply it to ESM-2. Our contributions are as follows. (1) We introduce a control-calibrated test of harm specificity, in which the harm triple is compared with all 84 triples of the nine tasks by an exact permutation test. Across four ESM-2 sizes and 81 layers, the harm triple reaches $p\leq0.05$ in 5 of 324 layer and estimator combinations, fewer than the 15.4 expected by chance. (2) We report signed zero-shot transfer among harm and control tasks with multiplicity control. Among 72 ordered task pairs per model, the pairs that survive Holm correction are signal-peptide-related control pairs, and no harm-to-harm pair survives at any size. (3) We measure readout, shortcut baselines, and fine-tuning seed variation at four model sizes. Composition baselines come within 0.05 of the pretrained mass-mean probes on virulence and peptide toxicity, and the fine-tuned virulence AUROC rises from 0.786 at 8M to 0.849 at 650M, more than five seed standard deviations. (4) We run a classifier-level causal test and a composition-sensitivity test. To our knowledge, this is the first ablation of a harm probe direction in fine-tuned PLM classifiers with random-direction and label-permuted nulls. Rank-one removal of a harm classifier's own probe direction from an intermediate layer lowers its AUROC by less than 0.01. A ProteinMPNN design set is flagged at 79\% to 100\%, and residue-shuffled copies are flagged at 57\% to 98\%.

\section{Related work}

\textbf{PLM capabilities and biosecurity risk.} PLMs trained with masked or autoregressive objectives on evolutionary-scale data yield representations that transfer to structure, function, and fitness prediction \citep{rao2019tape,rives2021biological,elnaggar2022prottrans,lin2023esm2,meier2021zeroshot} and can generate functional sequences \citep{madani2023progen,ferruz2022protgpt2,nijkamp2023progen2,hayes2025esm3}. The dual-use literature documents three weaknesses of current defenses. First, similarity-based screening misses AI-redesigned proteins of concern, as variants from open-source design tools evaded synthesis providers' screening software, prompting patches \citep{wittmann2025strengthening}. Second, model-level safeguards are brittle. SafeProtein jailbreaks ESM3 with success rates up to 70\% \citep{fan2025safeprotein}, and ProtGPT2 accepts arbitrary inputs, including toxins \citep{pope2025red}. Third, data-level mitigations are incomplete. Pretraining data filtering \citep{chen2025enhancing} and unlearning \citep{lucki2025adversarial} are standard defenses, yet for the genomic model Evo~2 excluded knowledge was rapidly recovered by fine-tuning \citep{wei2025best}. Because sequence similarity breaks down for redesigned proteins and external safeguards can be bypassed, we examine what the models learn internally and compare against identity-stratified composition baselines.

\textbf{Linear probing for harm-related signal.} Linear probes are the standard instrument for asking what a representation encodes \citep{alain2016understanding,belinkov2022probing}, and high probe accuracy leaves open whether a property is specifically represented. \citet{hewitt2019control} address this by comparing against control tasks and reporting selectivity. We apply the same logic at the level of the task. A panel of non-harm functional controls is analyzed with identical probes, and every harm-specific claim is evaluated against the panel. For the probe we use the mass-mean (difference-of-class-means) direction \citep{marks2023geometry}, which has no learned parameters, was found to generalize better and to be more causally implicated in model outputs than logistic-regression directions in language models, and underlies inference-time intervention \citep{li2023iti}. Mass-mean directions from different tasks, layers, and sizes can be compared geometrically, as our specificity analysis requires, and we complement them with whitened, nuisance-residualized, and logistic-regression estimators. In biological foundation models, probes have exposed dual-use signal in Evo~2 \citep{wei2025best}, in ESM-2 for redesigned toxins \citep{wadhwa2026toxin}, in ProGen2 for toxicity decodability \citep{burda2026inference}, and in ESM-family models for viral identity \citep{bigot2026viral}. Together these studies establish accessibility. To our knowledge none includes a non-harm functional control, and \citet{bigot2026viral} show that a dominant axis aligned with masked-reconstruction perplexity organizes ESM embeddings, which suggests that general axes may account for part of what harm probes read out.

\textbf{Causal interventions.} Readability and use are separate properties. Causal tests remove or add a probed direction and measure behavior. Amnesic probing \citep{elazar2021amnesic} and nullspace projection \citep{ravfogel2020null,belrose2023leace} remove linearly encoded information, while activation addition \citep{turner2023activation}, representation engineering \citep{zou2023representation}, and refusal-direction ablation \citep{arditi2024refusal} show that single directions can mediate behavior in language models, in line with the linear representation hypothesis \citep{park2024linear}. These studies motivate our intervention, which projects a probe direction out of the hidden states of a fine-tuned classifier at intermediate layers and measures the change in prediction quality. In PLMs, interventions have mostly used sparse-autoencoder (SAE) features to steer generation \citep{simon2025interplm}. The closest study to ours introduces logit diff amplification for toxicity mitigation in ProGen2 and reports that its difference-in-means addition and ablation baselines reduce generated toxicity symmetrically together with degraded sequence quality, which the authors attribute to global generative disruption \citep{burda2026inference}. That setting intervenes on generation, evaluates one decoder-only model, and, to our knowledge, does not test specificity to toxicity against non-harm directions. Our ablation targets classifier predictions across four sizes with random-direction and label-permuted nulls.

\textbf{Mechanistic interpretability and scale.} Attention analyses link PLM attention to structure and binding sites \citep{vig2021bertology}, and SAEs recover ESM-2 features aligned with binding sites, motifs, and domains \citep{simon2025interplm}, Gene Ontology terms \citep{gujral2025sparse}, and thermostability and localization \citep{adams2025mechanistic}. For toxins, 50 SAE features were linked to the signal that survives ProteinMPNN redesign \citep{wadhwa2026toxin}. SAE dictionaries are trained per model and layer, which complicates comparison across tasks and sizes, whereas direction geometry lets us test whether harm and non-harm directions are separable. Scale improves PLM representation quality \citep{rives2021biological,lin2023esm2,hayes2025esm3,kaplan2020scaling} and viral-identity probes stay near ceiling across scales \citep{bigot2026viral}, but without functional controls it is unclear whether such performance is harm-specific. We therefore pair every harm task with controls and estimate seed variation at every size.

\section{Methods}
\label{sec:methods}

We ask whether harm-associated labels are linearly readable from ESM-2, whether the directions that encode them are more similar to one another than directions of arbitrary non-harm tasks, and whether fine-tuned classifiers depend on them. The pipeline has nine binary tasks, one evaluation-only generated set, layer-wise extraction from pretrained and fine-tuned checkpoints, three probe families, four direction estimators, and four analyses of probe directions.

\subsection{Notation, models, and tasks}

Let $f$ be an ESM-2 encoder \citep{lin2023esm2} with $L$ transformer layers and hidden width $d$. For a sequence $x$ of $n$ residues and layer $\ell\in\{0,\dots,L\}$, $h^{(\ell)}_i(x)\in\mathbb{R}^{d}$ is the hidden state at residue position $i$, and
\begin{equation}
  \bar h^{(\ell)}(x)=\tfrac{1}{n}\textstyle\sum_{i=1}^{n}h^{(\ell)}_i(x)
  \label{eq:meanpool}
\end{equation}
is the mean-pooled representation used throughout the main text. Layer 0 is the embedding output and layer $L$ is the output after the final layer normalization. Because the pooled state at layer 0 depends only on amino acid composition, we never select it. Tasks are $\mathcal{T}=\mathcal{H}\cup\mathcal{C}$ with harm tasks $\mathcal{H}=\{\mathrm{PFT},\mathrm{VIR},\mathrm{PEP}\}$ and six non-harm controls $\mathcal{C}=\{\mathrm{SP},\mathrm{SP\text{-}trim},\mathrm{SEC},\mathrm{CHAN},\mathrm{ENZ},\mathrm{HORM}\}$. For task $t$, labels are $y\in\{0,1\}$, and $f_t$ is the model fine-tuned on $t$.

\textbf{Models.} We analyze ESM-2 with 8M (6 layers, $d{=}320$), 35M (12, 480), 150M (30, 640), and 650M (33, 1280) parameters, loaded through HuggingFace Transformers \citep{wolf2020transformers}.

\textbf{Harm tasks.} Appendix Table~\ref{tab:datasets} summarizes the tasks, and Appendix~\ref{app:data} gives the construction rules. The harm tasks are pore-forming toxins (PFT, D1), virulence factors (VIR, D2), and peptide toxicity (PEP, D3, the CAPTP benchmark of \citealt{jiao2024captp}). D1 negatives are transmembrane proteins matched for length and hydrophobic fraction. D2 contrasts virulence factors with housekeeping proteins of the same organisms, which makes it a functional-category contrast. D3 uses the official CAPTP partition and is also evaluated on a homology-aware variant (D3h).

\textbf{Controls.} The control panel gives each harm task a counterpart with the same biological role and a similar difficulty, which addresses the possibility that a single, easily separable control dominates the comparison. The signal-peptide task (SP, D4) is eukaryotic, whereas D1 and D2 are largely bacterial. D4 is separable from its first 30 residues alone. SP-trim (C1) is derived from D4 by removing the first 40 residues of every sequence, which eliminates the signal peptide. SEC (C2) contrasts bacterial secreted proteins with bacterial cytoplasmic proteins after the same 40-residue trim and is matched to the bacterial, secretion-related D2. CHAN (C3) contrasts bacterial ion channels with the D1 negatives and shares the membrane context of D1. ENZ (C4) contrasts bacterial amino-acid-biosynthesis and glycolysis enzymes with the D2 negatives, a functional-category contrast like D2. HORM (C5) contrasts hormone peptides with length-matched non-toxic peptides of D3. Controls D4 and C1 to C4 exclude entries annotated as toxins or virulence factors, and C5 excludes entries annotated as toxins. All sequences have at most 1022 residues and only standard amino acids. D5 contains 92 structure-conditioned sequences generated with ProteinMPNN \citep{dauparas2022proteinmpnn} from 10 pore-forming-toxin backbones and filtered for predicted fold quality. It is not novelty-filtered (Appendix~\ref{app:d5}) and is used for evaluation only.

\textbf{Splits and homology audit.} We cluster sequences of D1, D2, D4, and C1 to C5 with MMseqs2 \citep{steinegger2017mmseqs2} at 30\% identity and assign whole clusters to train, validation, and test (70/15/15, greedy, preserving class balance). D3 keeps the official CAPTP partition with 10\% of training held out for validation. D3h pools the D3 sequences and assigns whole MMseqs2 clusters to train, validation, and test (70/15/15) with the procedure used for the other tasks. An MMseqs2 audit at 30\% identity flags 58.8\% of the D3 test sequences against the training and validation sets, and a 5-mer similarity audit flags 42.4\% of D3 and 6.1\% of D3h test sequences, 0\% for D1, D2, D4, C1, C2, and C4, 4.5\% for C3, and 7.0\% for C5. Test sequences of task $j$ similar to training sequences of task $i$ are excluded from the cross-task evaluation of $(i,j)$.

\subsection{Fine-tuning, probes, and direction estimators}

Each model is fine-tuned per task with the standard ESM-2 sequence-classification head on the \cls{} state (Appendix~\ref{app:ft}). The best-validation checkpoint is scored once on test. For D1 to D4 every size is fine-tuned with seeds 42 and 1 to 4, and we report the mean and standard deviation over the five seeds. The causal analysis additionally uses fine-tuned classifiers for C2 and C4.

We extract $\bar h^{(\ell)}(x)$ at every layer from the pretrained models. All probes and directions are fitted on training rows only.

\textbf{Mass-mean probe (MMProbe).} The primary probe has no learned parameters \citep{marks2023geometry}. Its direction is the normalized difference of class means,
\begin{gather}
  \hat d_t^{(\ell)} = (\mu_{t,+}^{(\ell)} - \mu_{t,-}^{(\ell)}) / \bigl\lVert \mu_{t,+}^{(\ell)} - \mu_{t,-}^{(\ell)} \bigr\rVert_2, \label{eq:mmprobe}\\
  s_t^{(\ell)}(x) = \bigl\langle \bar h^{(\ell)}(x), \hat d_t^{(\ell)} \bigr\rangle,
  \end{gather}
where $\mu_{t,\pm}^{(\ell)}$ are the mean training representations of positive and negative sequences. AUROC is computed from the raw projection.

\textbf{Logistic-regression (LRProbe) and MLP probes, and layer selection.} The secondary probes are L2-regularized logistic regression ($C{=}1$) and a one-hidden-layer MLP with 256 hidden units, an L2 penalty of 0.01, and early stopping, both on standardized features. For each model and task we select the layer with the highest validation AUROC of the mass-mean probe (ties go to the lower layer) and report the test AUROC of all three probes at that layer (Appendix Table~\ref{tab:layers}).

\textbf{Direction estimators.} Because cosine similarity between task directions requires a shared coordinate system, we compute directions of all nine tasks at the same layer $\ell$ with four estimators. The \emph{raw} estimator is $\hat d_t^{(\ell)}$ of Equation~\ref{eq:mmprobe}. The \emph{whitened} estimator computes the class-mean difference in coordinates whitened by the ridge-regularized covariance of the pooled training representations of all nine tasks (ridge $0.01\,\mathrm{tr}(\Sigma)/d$).%
\ The \emph{residualized} estimator computes the class-mean difference after regressing out log sequence length and the 20 amino-acid fractions from the representations (ridge regression fitted on the pooled training rows of all nine tasks).
\ The \emph{LR} estimator divides each weight of the logistic-regression probe by the training standard deviation of its feature, which expresses the direction in the raw coordinates of the representation, and normalizes the result.

\subsection{Analyses of probe directions}

\textbf{Geometry and the harm-triple permutation test.} A shared harm direction predicts that the three harm directions are more similar to one another than to the directions of the controls. Because sign is arbitrary, we use absolute cosines $c_{ij}=|\langle\hat d_i,\hat d_j\rangle|$. For a triple $S\subset\mathcal{T}$ of tasks we define
\begin{equation}
  \Delta(S)=\frac{1}{3}\sum_{\{i,j\}\subset S}c_{ij}\,-\,\frac{1}{18}\sum_{i\in S}\sum_{j\in\mathcal{T}\setminus S}c_{ij}.
  \label{eq:spec}
\end{equation}
The first term is the mean within-triple similarity, and the second is the mean similarity between the triple and the six remaining tasks. The statistic of the harm triple is compared with the statistics of all $\binom{9}{3}=84$ triples, and the one-sided exact $p$-value is the fraction of triples with $\Delta(S)\geq\Delta(\mathcal{H})$. Its smallest attainable value is $1/84=0.012$. The null distribution of $\Delta(S)$ has mean zero by construction. The test is computed at every layer and for every estimator, and a cosine between random directions has standard deviation $1/\sqrt{d}$. Intervals for the cosine summaries use 50 cluster-bootstrap resamples.

\textbf{Signed zero-shot transfer.} For an ordered pair $(i,j)$ we score the test set of task $j$ with $\hat d_i^{(\ell_i)}$ at the layer $\ell_i$ selected for $i$, without refitting, and report the signed AUROC $A_{ij}$ with the positive class of $j$ as labeled. Signed values avoid the inflation that a polarity-free AUROC introduces. The null distribution comes from 2000 source directions rebuilt from label-permuted source data with class sizes kept, the $p$-value is two-sided against this null, and Holm and Benjamini-Hochberg corrections are applied over the 72 ordered pairs of the nine tasks. With 2000 null draws the smallest attainable Holm-adjusted $p$ is $72/2001=0.036$, which prevents ranking significant pairs against each other. Test rows of $j$ that are similar to training sequences of $i$ are excluded, and intervals are cluster bootstraps with 300 resamples. We summarize four categories of pairs, harm to harm, harm to control, control to harm, and control to control.

The ablation, baseline, and D5 protocols are given in Appendix~\ref{app:analyses}.

\textbf{Evaluation and uncertainty.} The primary metric is AUROC on the held-out test split. Probe intervals are cluster bootstraps in which test sequences are resampled by homology group, defined by joining sequences that share at least 30\% of the 5-mers of the shorter sequence (300 resamples, and 500 for the similarity strata of D3), which prevents homologous test sequences from being treated as independent. We call differences between model sizes descriptive unless they exceed the seed variation reported in Appendix Table~\ref{tab:seeds}. Seed effects across sizes are assessed with exact permutation tests over the five seeds of two sizes (smallest attainable two-sided $p=2/252=0.008$).

\section{Results}
\label{sec:results}

\subsection{Linear readout across tasks, sizes, and probe families}

Mass-mean probes on pretrained representations reach AUROC 0.904 to 0.960 on D1, 0.700 to 0.739 on D2, and 0.877 to 0.899 on D3 (0.809 to 0.849 on the homology-aware D3h, Appendix Table~\ref{tab:probe}). Logistic-regression probes reach 0.949 to 0.971 on D1, 0.771 to 0.809 on D2, and 0.936 to 0.954 on D3, and MLP probes reach 0.956 to 0.969, 0.802 to 0.842, and 0.946 to 0.971 (Appendix Table~\ref{tab:probe_lrmlp}). Logistic-regression probes exceed mass-mean probes by 0.03 to 0.09 on D2 and D3, which indicates that the class-mean direction recovers only part of the linearly available information. MLP probes exceed logistic-regression probes by 0.01 to 0.06 on D2, D3, and D3h, a margin that suggests a modest nonlinear component of the readable signal.

The controls span the difficulty range of the harm tasks. D4, C2, and C3 are near ceiling (mass-mean AUROC 0.971 to 1.000), and C2 and C3 remain composition-solvable (composition baselines 0.968 and 0.993), whereas C1 (0.886 to 0.967), C4 (0.751 to 0.843), and C5 (0.723 to 0.876) fall in the range of the harm tasks. Removing the first 40 residues lowers the signal-peptide task from 0.971 to 0.993 down to 0.886 to 0.967, which shows that C1 retains a signal in the mature protein after the N-terminal shortcut is removed.

Fine-tuned classifiers, averaged over five seeds, reach 0.955 to 0.977 on D1, 0.786 to 0.849 on D2, 0.964 to 0.972 on D3, and 1.000 on D4 (Appendix Table~\ref{tab:ft}). D2 is the hardest task and the only one with a clear trend over sizes. Its fine-tuned AUROC rises monotonically from 0.786 at 8M to 0.849 at 650M. The 0.063 gain is 5.4 times the seed standard deviation pooled over the four sizes (0.0115), and the exact permutation test over the five seeds of 8M and 650M gives the smallest attainable $p=0.008$ (Appendix Tables~\ref{tab:seeds} and~\ref{tab:seed_values}). On D1 the 650M model (0.977) exceeds the other three sizes (0.955 to 0.961), and the three smaller sizes do not improve with size. On D3 the gain from 8M to 650M is 0.006, which is 2.3 pooled standard deviations. The pretrained mass-mean probe on D2 shows no such trend (0.700, 0.725, 0.739, 0.711), whereas the MLP probe rises from 0.802 to 0.842, which suggests that the benefit of scale on virulence appears in nonlinear readout and fine-tuning.

\subsection{Shortcut baselines}

Length alone gives AUROC 0.386 to 0.608 across the ten task variants, which marks length as a weak shortcut. Composition-based baselines explain much of the pretrained readout on several tasks (Appendix Table~\ref{tab:baselines}). On D2, D3, C2, and C3 the mass-mean probe exceeds the composition baseline by at most 0.049 at every size, and on D3 the dipeptide baseline (0.927) exceeds the probe (0.877 to 0.899). These statements concern the mass-mean probe, whereas on D2 the logistic-regression and MLP probes exceed the composition baseline (0.690) by 0.08 to 0.12 and 0.11 to 0.15, on D3 the logistic-regression probe exceeds the dipeptide baseline by 0.01 to 0.03, and on D3h it matches the composition baseline within 0.01. Composition-sensitive tasks of this kind admit a mechanism in which the class-mean direction aligns with composition-related axes of the representation, and probe accuracy then identifies the label without identifying the function behind it. D1 and C1 behave differently, because the probe exceeds the composition baseline by 0.078 to 0.135 on D1 and by 0.109 to 0.190 on C1, and the gap on C1 grows with model size. On D4 the first 30 residues alone give 0.973, which indicates that D4 is solved from the N-terminus. On C2 the first 30 residues after the trim still give 0.871, which indicates a residual N-terminal signal in this control.

Stratifying D3 by similarity to the training set shows where the probe adds information (Appendix Table~\ref{tab:baseline_strat}). In the low-similarity stratum (371 sequences) the pretrained probe (0.877 to 0.887) is within 0.01 of the composition (0.882), first-30 (0.877), and dipeptide (0.884) baselines. In the high-similarity stratum (477 sequences) the dipeptide baseline reaches 0.966, against 0.879 to 0.919 for the probe. A nearest-neighbor BLAST baseline is at chance (0.501) on the 492 sequences with identity below 25\% or no hit (Appendix Table~\ref{tab:blast}). The homology-aware D3h lowers the probe AUROC by 0.04 to 0.09 relative to D3 and places it below the composition baseline at every size (by 0.010 to 0.051, for example 0.809 against 0.860 at 650M). Because the D3h test set is drawn from the pooled sequences and the probe is fitted on a different training split, the drop combines the reduction in homology with a change in test-set composition. In the low-similarity stratum of D3 the probe stays at 0.877 to 0.887, which indicates that reduced homology alone accounts for little of the drop.

\subsection{Direction geometry}

\textbf{Hypothesis.} If harm is represented along a dedicated axis, the harm triple has a positive statistic $\Delta(\mathcal{H})$ that ranks near the top of the 84 triples. Appendix Table~\ref{tab:geom} reports the exact permutation test at every layer for the four estimators.

\begin{figure}[t]
\centering
\includegraphics[width=\columnwidth]{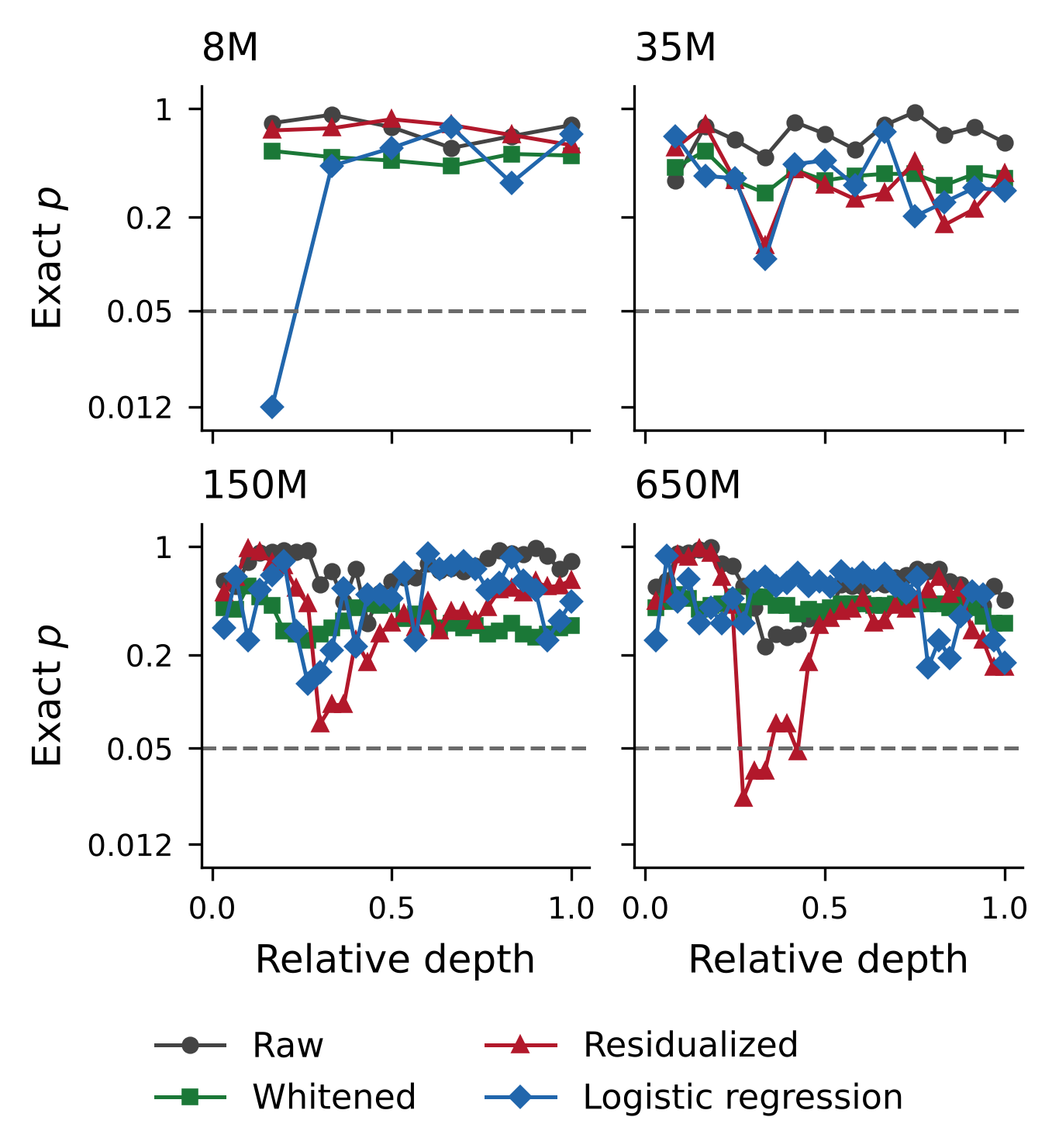}
\caption{Exact permutation $p$ of the harm triple against all 84 triples at every layer of each ESM-2 size (mean-pooled pretrained directions, original D3). The dashed line marks $p=0.05$, and the smallest attainable value is 0.012.}
\label{fig:harm_p}
\end{figure}

Raw and whitened directions never single out the harm triple (Figure~\ref{fig:harm_p}, smallest $p=0.226$ for raw and 0.250 for whitened directions, with median $p$ between 0.32 and 0.77 across models). The LR directions reach the smallest attainable $p=0.012$ at layer 1 of the 8M model, and the other three models have smallest $p$ of 0.107 or larger. Overall 5 of the 324 layer and estimator combinations reach $p\leq0.05$, fewer than the 15.4 expected under the null (a rejection probability of 4/84 for each combination), although the combinations are correlated across layers. Homology-aware D3h gives the same counts (Appendix Table~\ref{tab:geom_hom}).

Because SP-trim derives from SP and several controls reuse negatives of the harm tasks, the 84 triples are not independent, and the $p$-value describes the rank of the harm triple within this reference class. Restricting the comparison to narrower classes that exclude triples with two signal-peptide-family tasks, triples with a matched harm-control pair, both, or all triples that contain a harm task gives 3 to 12 of the 324 combinations at $p\leq0.05$ against 14.7 to 15.4 expected (Appendix Table~\ref{tab:sens}).

The raw cosines among all nine tasks are large relative to chance (mean absolute values of 0.17 to 0.34, against an expected absolute cosine of $\sqrt{2/(\pi d)}=0.022$ to 0.045 between random directions of width $d=1280$ to 320) and fall to 0.05 to 0.10 after whitening. Against random directions, 24 to 34 of the 36 task pairs have significantly large raw cosines at the two layers per model examined (3000 draws, smallest attainable $p=0.00033$), against 7 to 11 pairs when the null uses directions fitted with permuted labels and 1 to 4 pairs after Holm correction. No harm-to-harm pair remains significant after Holm correction against the label-permuted null in any model. A shared high-variance axis of the representation is consistent with this pattern, and it would inflate every pairwise cosine without favoring any particular triple. Residualization leaves it in place, whereas whitening removes it and still shows no higher within-triple similarity for the harm triple than for arbitrary triples.

Among the four estimators, only the nuisance-residualized one gives a trend with size. The smallest $p$ is 0.583, 0.131, 0.071, and 0.024 at 8M, 35M, 150M, and 650M, and at 650M four of 33 layers reach $p\leq0.05$ (layers 9 to 11 and 14), where the harm triple has mean absolute cosine 0.536 against 0.243 for harm-to-control pairs at layer 9. A possible mechanism is that larger models allocate less variance to nuisance axes, which lets residualized harm directions align. This analysis is exploratory, because the $p$-values are uncorrected over four estimators and 81 layers.

The mean squared cosine among the nine directions implies isotropic-equivalent dimensions with a median over layers of 9 to 14 for raw and residualized directions, 49 to 74 for whitened directions, and 92 to 173 for logistic-regression directions against widths of 320 to 1280. Correspondingly, a shift of the harm-triple statistic by 3 standard deviations of the 84 values would have been detected with power of 0.57 to 0.85, whereas shifts of 2 and 4 standard deviations would have been detected with power of 0.14 to 0.49 and at least 0.99 (Appendix Table~\ref{tab:power}). A shared multidimensional subspace in which the three harm tasks use different directions would not raise the pairwise cosines, and testing for such a subspace requires comparisons of spans, for example by principal angles.

\subsection{Signed zero-shot transfer}

\textbf{Hypothesis.} A shared harm direction predicts that a direction fitted on one harm task scores the other harm tasks above the null.

Across the 72 ordered pairs per model (Appendix Table~\ref{tab:transfer}), harm-to-harm pairs have mean signed AUROC of 0.611 to 0.680, above harm-to-control pairs (0.516 to 0.592) in all four sizes with D3, and slightly below them at 150M with D3h (0.579 against 0.589). The category means consequently carry a modest positive signal between harm tasks, and conclusions rest on the multiplicity-controlled pair-level tests. No individual harm-to-harm pair is distinguishable from its null after correction, with smallest raw $p$ of 0.251, 0.152, 0.134, and 0.059 at 8M to 650M. The pairs that survive Holm correction are control pairs of the signal-peptide family (SP, SP-trim, and SEC), with 2, 2, 3, and 1 such pairs at 8M to 650M (Appendix Table~\ref{tab:transfer_pairs}). Examples are SP-trim$\to$SP (signed AUROC 0.950 to 0.999) and SP-trim$\to$SEC (0.991 at 150M). The pairs between SP and SP-trim are scored on 64 test sequences (SP$\to$SP-trim) and 78 (SP-trim$\to$SP) after 198 and 193 rows are excluded, which gives wide intervals. The pattern fits a shared secretion-related direction that survives the 40-residue trim. Because SP and SP-trim share a data source, the transfer between them indicates that the trimmed control keeps the signal of its parent task. The one pair that crosses data sources and survives Holm correction, SP-trim$\to$SEC at 150M, carries the evidence that the test detects a shared direction.

\subsection{Rank-one ablation in fine-tuned classifiers}

\textbf{Hypothesis.} If a fine-tuned classifier relies on a dedicated direction, projecting the pretrained probe direction out of its intermediate hidden states lowers AUROC more than random or label-permuted directions and more than directions of other tasks.

Appendix Table~\ref{tab:causal} summarizes the $6\times6$ grid of classifiers and directions at one layer per model, and Appendix Table~\ref{tab:causal_own} lists the own-direction cells with their nulls. Own-direction drops for the harm tasks are at most 0.0082 (D1 at 35M), and the off-diagonal drops average between $-$0.0012 and 0.0008 across sizes. Across all 144 cells, none exceeds 0.02. The largest own-direction drop belongs to the secretion control C2 at 8M (0.019), and the largest off-diagonal drop is 0.0145 for the D2 classifier at 650M when the D1 direction is removed. Five of the 12 harm own-direction cells exceed the random-null mean by more than three null standard deviations, whereas the absolute drops remain below 0.01 AUROC. The classifiers consequently keep their AUROC when a single pretrained probe direction is removed at two-thirds depth, for harm tasks and for controls alike. A mechanism consistent with this outcome is redundancy, in which later layers recompute the label from many directions, which would compensate for rank-one removal at one layer. Random directions change AUROC by 0.0002 to 0.0003 on average in magnitude and label-permuted directions by 0.0005 to 0.0021, and with 10 draws the empirical $p$ saturates at 0.09, which means the comparison rests on the effect sizes. The largest harm own-direction drop (0.0082) is within the range of the seed standard deviations of fine-tuned AUROC on D1 to D3 (0.0016 to 0.0182). Because the ablated direction is fitted on pretrained mean-pooled states and projected out of a classifier that reads the \cls{} state after fine-tuning, the test measures reliance on the pretrained direction at the ablated layer.

\subsection{Composition sensitivity of generated designs}

The D1 probe flags 79\% (8M), 84\% (35M), 99\% (150M), and 100\% (650M) of the 92 D5 designs (Appendix Table~\ref{tab:d5}), at thresholds whose true-positive rate on the D1 test set is 0.82 to 0.90 and whose false-positive rate is 0.02 to 0.10. Against D1 test negatives, the designs reach AUROC values of 0.926, 0.968, 0.994, and 1.000 at the four model sizes. Residue-shuffled copies, which keep length and composition and remove order, are flagged at 0.565, 0.815, 0.837, and 0.978, and dipeptide-preserving shuffles at 0.750, 0.870, 0.848, and 0.946. Composition and dipeptide statistics consequently account for most of the flagging at 35M and 650M, and the gaps between designs and residue-shuffled copies at 8M (0.23) and 150M (0.15) leave room for some order-dependent signal. At 35M, 150M, and 650M the flag rate also exceeds the true-positive rate on held-out natural D1 positives (0.82 to 0.90), which indicates that designs sharing at most 43\% identity with D1 sequences fall in the region of the readout occupied by the D1 positives. A flag indicates a probe score above a threshold, and the predicted structural similarity of a design to a toxin parent leaves its biological toxicity undetermined.

The flag rate also varies with the parent structure. The designs that the two smaller models miss come mainly from $\alpha$-helical parents (2WCD: 0.2 at 8M and 0.1 at 35M, 1QOY: 0.5 at both), whereas $\beta$ parents are flagged at 0.7 to 1.0 (Appendix Table~\ref{tab:d5_parent}). Identity to D1 cannot be separated from the parent, because the 25 designs with at least 0.40 identity come from three $\beta$ parents and are flagged at 0.96 at 8M and 35M, against 0.72 and 0.78 for the 64 designs with 0.30 to 0.40 identity (Appendix Table~\ref{tab:d5_ident}). With 10 parents the intervals at these sizes are wide, whereas the 650M interval collapses because every design is flagged.

A strict novelty filter (no hit to a reviewed toxin and under 25\% identity to any D1 sequence) would have removed every generated design, because 91\% of the full design set had a BLAST hit to a reviewed toxin and 99\% were at least 30\% identical to some D1 sequence. The 92 evaluated designs are the lowest-identity ones that passed a fold-quality gate (median identity to the closest D1 sequence 0.37, range 0.25 to 0.43, with 89\% carrying a toxin hit), which differs from \citet{wadhwa2026toxin}, for whom BLAST detected none of 643 redesigned toxins.

\section{Discussion, limitations, and recommendations}
\label{sec:discussion}

\textbf{What the evidence supports.} Harm labels are linearly readable from ESM-2 representations, and composition baselines come within 0.05 of the pretrained mass-mean probe on virulence and peptide toxicity, whereas logistic-regression and MLP probes exceed them on virulence by 0.08 to 0.15. Across four sizes and 81 layers, the harm triple does not show higher within-triple similarity than arbitrary triples of the nine tasks, the only shared directions that survive correction in the transfer analysis link signal-peptide-related controls, and rank-one removal of a probe direction at one intermediate layer leaves fine-tuned AUROC nearly unchanged. These results show no evidence of a single shared harm direction across these heterogeneous tasks, and other forms of harm-specific structure remain open. Composition-preserving shuffles are flagged at 57\% to 98\%, which limits what a flag can certify in a probe-gated design loop.

\textbf{Why harm directions may not be more similar.} The three harm tasks differ in sequence length (peptides against full-length proteins), taxonomic source, and contrast class, and a shared harm axis would have to cut across these differences while the controls vary along the same dimensions. An arbitrary triple of tasks is therefore a fair reference class for the harm triple. The 650M residualized result is exploratory because it is uncorrected over four estimators and 81 layers.

\textbf{Limitations and recommendations.} Test sets are small for D1 ($n=99$) and C5 ($n=71$), and cluster bootstraps reduce but do not remove the dependence among homologous sequences. C2 and C3 remain near ceiling, and C2 keeps a residual N-terminal signal. Intermediate-difficulty controls matched to the bacterial, membrane-associated D1 and D2 sequences would therefore add power. D3 is homologous by construction, and the homology-aware D3h lowers the fraction of test sequences flagged by the 5-mer audit from 42.4\% to 6.1\%. Because ESM-2 was pretrained on UniRef50, identity to the fine-tuning set differs from novelty to the model. Because D5 has 92 designs from 10 backbones with a median identity of 0.37 to D1, a novelty-filtered design set is needed to test flagging without homology. The study covers curated-label classification in ESM-2 alone, and other architectures and harmful design remain to be examined. The cosine analysis compares single directions and cannot rule out a shared multidimensional subspace in which the harm tasks use different directions, which comparisons of spans such as principal angles would address. The rank-one ablation removes one direction, fitted on pretrained mean-pooled states, at one layer of classifiers that read the \cls{} state. It bounds reliance only at that layer, with 10 null draws restricting the comparison to effect sizes, and ablations over several layers and directions are required to test the redundancy mechanism. The transfer test has limited sensitivity to weak shared signals, and SP and SP-trim share a data source and do not form independent positive controls. For deployment, we recommend that a probe-based harm monitor be validated with a panel of non-harm controls analyzed with identical probes, composition and dipeptide baselines with identity-stratified results, a multiplicity-controlled test of any claimed cross-task direction, seed variation at every model size, and shuffled copies of any evaluated design set.

\textbf{Broader impacts and safeguards.} We analyze classifiers of public, curated labels and do not generate or improve harmful proteins. Because the D5 sequences are biosecurity-sensitive, we report aggregates only. Code, frozen splits, and result files are available at \url{https://github.com/edric-hao/toxic-relationships}.

\bibliography{citations}

\appendix

\section{Dataset construction}
\label{app:data}

All tasks share the following filters. Sequences containing non-standard residues are removed, the minimum length is 20 residues (5 for D3 and C5, 50 for C3 and C4, 60 for C1 and C2 after the 40-residue trim, which requires at least 100 residues before it), and the maximum length is 1022 residues, which lets every sequence fit in one ESM-2 context and removes the need for truncation or windowing. For D1, D2, and D4, positives and negatives are length-matched one-to-one by greedy sampling without replacement, which is intended to make each task class-balanced.

\begin{table*}[!tbp]
\centering
\small
\setlength{\tabcolsep}{3pt}
\caption{Harm tasks and the original signal-peptide control. Positives and negatives are length-matched one-to-one for D1, D2, and D4. The five matched controls are defined in Table~\ref{tab:controls}.}
\label{tab:datasets}
\begin{tabular}{@{}p{0.95cm}p{3.1cm}p{5.0cm}p{2.6cm}@{}}
\toprule
Task & Positives & Negatives & Matching \\
\midrule
D1 PFT & TCDB superfamily 1.C \citep{saier2021tcdb} & Reviewed UniProt \citep{uniprot2023} transmembrane proteins, excluding TCDB entries, toxin or virulence-annotated entries, and entries with three excluded Pfam domains & Length ($\pm$15\%), hydrophobic fraction, TM count \\
D2 VIR & Reviewed UniProt virulence-keyword entries & Same-organism reviewed housekeeping proteins (ribosomal, DNA repair, enzymes) & Length ($\pm$20\%), taxonomy \\
D3 PEP & CAPTP toxic peptides \citep{jiao2024captp} & CAPTP non-toxic peptides & Official split \\
D4 SP & Eukaryotic signal-peptide proteins, SignalP~6.0 probability $\geq 0.9$ \citep{teufel2022signalp6} & Eukaryotic cytoplasmic proteins without signal peptide & Length ($\pm$15\%) \\
\bottomrule
\end{tabular}
\end{table*}

\paragraph{D1: pore-forming toxins (PFT).} Positives are proteins of TCDB superfamily 1.C \citep{saier2021tcdb}. We remove entries whose TCDB header description contains fragment or complex terms (``fragment'', ``partial sequence'', ``partial cds'', ``truncated'', ``complex of'', ``multi-subunit'', ``multicomponent'', ``subunit of'') or computational-annotation terms (``putative'', ``predicted'', ``hypothetical'', ``uncharacterized'', ``by similarity''). Negatives are drawn from reviewed UniProt \citep{uniprot2023} entries carrying the Transmembrane keyword (KW-0812). From this pool we remove entries present anywhere in TCDB, entries carrying keywords KW-0800 (Toxin), KW-0813 (Transport), KW-0929 (Antimicrobial), or KW-0843 (Virulence), and entries with three excluded Pfam \citep{mistry2021pfam} domains. Candidates must have at least one transmembrane segment, defined as a maximal run of consecutive 19-residue windows whose mean Kyte-Doolittle hydropathy \citep{kyte1982simple} is at least 1.6. To remove composition shortcuts we retain only candidates whose hydrophobic-residue fraction (residues A, V, L, I, M, F, W, C) falls within one standard deviation of the positive mean, and then match each positive to one negative of similar length (within 15\%) and transmembrane-segment count (off by at most one). Positives and negatives are jointly clustered with CD-HIT \citep{fu2012cdhit} at 40\% identity. Any positive whose matched negative was removed (and vice versa) is dropped to preserve the pairing.

\paragraph{D2: virulence factors (VIR).} Positives are reviewed UniProt entries with the Virulence keyword (KW-0843), excluding entries that also carry housekeeping annotations (ribosomal protein, KW-0689, and DNA repair, KW-0234). Negatives are reviewed housekeeping proteins from the same organism as each positive, defined as entries with the ribosomal-protein or DNA-repair keyword or with an EC number (a broad proxy for metabolic enzymes), excluding entries carrying keywords KW-0800, KW-0813, KW-0929, or KW-0843. When fewer than three candidates exist for an organism we fall back to its species and then to its genus, and the taxonomic level of each match is recorded. Each positive is matched to one negative of similar length (within 20\%). For \emph{Streptococcus pyogenes} and \emph{S.\ pneumoniae} we additionally exclude the moonlighting enzymes glyceraldehyde-3-phosphate dehydrogenase (EC 1.2.1.12) and enolase (EC 4.2.1.11). Pooled sequences are clustered with CD-HIT at 40\% identity and unpaired sequences are dropped.

\paragraph{D3: peptide toxicity (PEP).} We use the CAPTP benchmark \citep{jiao2024captp} with its official files (\texttt{train\_data.txt}, \texttt{test1.txt}, \texttt{test2.txt}).\footnote{\url{https://github.com/jiaoshihu/CAPTP}} Within each file we remove sequences with non-standard residues and exact duplicates. The test set is \texttt{test1.txt}, which contains \texttt{test2.txt}. Each test sequence is flagged by a Boolean column that marks membership in \texttt{test2.txt}, which we report as a separate subset without altering the test set. Test sequences identical to a training sequence are removed. The official partition is not re-clustered. A stratified 10\% of the training file is held out for validation. The final test set contains 1126 sequences (28.4\% toxic). Of the 5375 D3 negatives, 4561 match a reviewed UniProt entry at 90\% identity and coverage. Seventeen of these carry the toxin or virulence keyword, 3 in test and 14 in train. Removing them changes the test AUROC of the mass-mean and logistic-regression probes by at most 0.002 at every size, which supports retaining the official split.

\paragraph{D4: signal peptides (SP, control).} To test whether the structure we identify is specific to harm, we include a non-harm functional task built from eukaryotic proteins (taxonomy ID 2759). Positives are reviewed UniProt entries with the signal-peptide keyword (KW-0732) that carry neither KW-0800 nor KW-0843. We sample up to 1500 and keep those with a SignalP~6.0 \citep{teufel2022signalp6} signal-peptide probability of at least 0.9. Negatives are reviewed eukaryotic entries with the cytoplasm keyword and without KW-0732, excluding entries carrying keywords KW-0800, KW-0813, KW-0929, or KW-0843, and entries for which SignalP assigns a signal-peptide probability of at least 0.9. Each positive is matched to one negative of similar length (within 15\%), and the pooled sequences are processed as for D1 and D2. Because all D4 sequences are eukaryotic, its sequence statistics differ from those of the largely bacterial D1 and D2 sets.

\paragraph{Matched controls C1 to C5.} The five additional controls follow shared rules. All are binary tasks with standard residues only and at most 1022 residues, and sequences come from reviewed UniProt (Swiss-Prot) entries unless noted. C1 to C4 exclude entries that carry the UniProt toxin keyword (KW-0800) or the virulence-factor keyword (KW-0843), and C5 excludes the toxin keyword. Splits are 70/15/15 by whole homology clusters, using MMseqs2 at 30\% identity and coverage 0.5, which keeps every cluster within one split. Positives are capped at 1200 per class, and the sampling seed is 0. Controls C2 to C5 are matched to harm tasks at the level of biological role, C1 is matched to D4, and only C5 has length-matched negatives. The other controls differ in length from their matched harm task, which the length-only baseline (AUROC 0.39 to 0.61) reflects. Table~\ref{tab:controls} lists the definitions.

\begin{table*}[!tbp]
\centering
\small
\setlength{\tabcolsep}{3pt}
\caption{Definitions of the matched controls. The 40-residue trim removes the first 40 residues of every sequence of C1 and C2 and requires at least 60 residues to remain.}
\label{tab:controls}
\begin{tabular}{@{}p{1.1cm}p{3.7cm}p{3.7cm}p{3.0cm}@{}}
\toprule
Task & Positives (label 1) & Negatives (label 0) & Matched to \\
\midrule
C1 SP-trim & The D4 signal-peptide positives, after the 40-residue trim & The D4 negatives, after the 40-residue trim & D4, with the N-terminal shortcut removed \\
C2 SEC & Bacterial (taxonomy ID 2) proteins with the Secreted location term (SL-0243) and a signal-peptide feature, after the 40-residue trim & Bacterial proteins with the Cytoplasm location term (SL-0086) and no signal peptide, after the 40-residue trim & D2, as a bacterial, secretion-related task \\
C3 CHAN & Non-toxin bacterial ion channels (keyword KW-0407) & The D1 negatives, excluding any entry that is an ion channel in any organism & D1, with the same negatives and membrane context \\
C4 ENZ & Bacterial amino-acid-biosynthesis (KW-0028) or glycolysis (KW-0324) enzymes & The D2 negatives & D2, as a functional-category contrast \\
C5 HORM & Hormone peptides (KW-0372) of 5 to 60 residues from any taxon, excluding toxins & D3 non-toxic peptides, sampled to match the length histogram of the positives in 10 bins & D3 \\
\bottomrule
\end{tabular}
\end{table*}

\paragraph{Effect of the trim.} Signal peptides are typically 15 to 30 residues long, which means that removing 40 residues eliminates the signal peptide and part of the mature N-terminus. The original D4 probe scores 0.971 to 0.993, and the trimmed task C1 scores 0.886 at 8M and 0.967 at 650M, which shows that the classes remain separable in the mature protein. C2 inherits the trim, and its first-30-residue baseline (0.871) shows that residual N-terminal information remains.

\paragraph{Reused negatives and sources.} C3, C4, and C5 reuse the negatives of D1, D2, and D3, which means that zero-shot transfer between a harm task and its matched control involves shared negatives. The transfer analysis drops test rows that are too similar to the source training set, and the number of excluded rows is reported in Appendix Table~\ref{tab:transfer_pairs}. C2, C3, and C4 are bacterial, and C5 includes entries from other taxa. C1 derives from D4 and inherits its sourcing.

\paragraph{Homology-aware D3 (D3h).} D3h pools the sequences of D3 and assigns whole MMseqs2 clusters to training, validation, and test sets with a 70/15/15 split, which gives 5260 training, 1127 validation, and 1126 test sequences with 28.5\%, 28.5\%, and 28.4\% toxic.

\paragraph{Splits and homology audit.} For D1 and D2 we cluster all sequences with MMseqs2 \citep{steinegger2017mmseqs2} at 30\% identity (coverage 0.8, coverage mode 1), for C1 to C5 at 30\% identity with coverage 0.5, and D4 is processed in the same way as C1 to C5, with a joint CD-HIT pass at 40\% identity before the split. We assign whole clusters to training, validation, and test sets with a greedy, label-balanced bin-packing procedure targeting a 70/15/15 split of sequences. An MMseqs2 audit at 30\% identity with coverage 0.5 flags test sequences with a neighbor in the training or validation set of the same dataset in 5 of 99 (D1), 18 of 274 (D2), 662 of 1126 (D3), and 1 of 271 (D4) cases. The bootstrap groups and the 5-mer audit use a separate criterion, in which two sequences are joined when they share at least 30\% of the 5-mers of the shorter sequence (5-mers that occur in more than 300 sequences are ignored). The 5-mer audit (fraction of shared 5-mers at least 0.3) flags 477 of 1126 D3 test sequences (42.4\%), 69 of 1126 for D3h (6.1\%), 7 of 157 for C3 (4.5\%), and 5 of 71 for C5 (7.0\%), and none of the remaining tasks. Across tasks, the audit excludes from the transfer evaluation of each ordered pair the test rows of the target task that are similar to training sequences of the source task (the counts are listed in Appendix Table~\ref{tab:transfer_pairs}). The splits are never modified. Table~\ref{tab:app_sizes} gives the split sizes.

\begin{table*}[!tbp]
\centering
\small
\caption{Split sizes of the frozen splits: number of sequences, with the fraction of positives in parentheses. D5 is a generated evaluation set of 92 sequences, all positive.}
\label{tab:app_sizes}
\begin{tabular}{lccc}
\toprule
Dataset & Train & Validation & Test \\
\midrule
D1 PFT & 524 (48.9\%) & 102 (54.9\%) & 99 (50.5\%) \\
D2 VIR & 1382 (50.0\%) & 272 (51.5\%) & 274 (51.5\%) \\
D3 PEP & 5748 (28.5\%) & 639 (28.5\%) & 1126 (28.4\%) \\
D3h PEP & 5260 (28.5\%) & 1127 (28.5\%) & 1126 (28.4\%) \\
D4 SP & 1269 (45.9\%) & 272 (46.0\%) & 271 (45.8\%) \\
C1 SP-trim & 1229 (45.9\%) & 262 (45.8\%) & 262 (45.8\%) \\
C2 SEC & 1118 (50.0\%) & 240 (50.0\%) & 240 (50.0\%) \\
C3 CHAN & 790 (67.7\%) & 158 (65.8\%) & 157 (65.6\%) \\
C4 ENZ & 1337 (50.1\%) & 286 (50.0\%) & 285 (50.2\%) \\
C5 HORM & 339 (57.5\%) & 72 (56.9\%) & 71 (57.7\%) \\
D5 generated & n/a & n/a & 92 (100\%) \\
\bottomrule
\end{tabular}
\end{table*}

\section{Fine-tuning, representation, and probe details}
\label{app:ft}

\paragraph{Fine-tuning.} Each model is fine-tuned per task with a standard sequence-classification head on the \cls{} representation (dense layer, $\tanh$, dropout, and a linear layer to two logits). All transformer layers are updated. We minimize cross-entropy with AdamW \citep{loshchilov2019adamw} at a learning rate of $10^{-5}$ and weight decay 0.01, with a cosine schedule and 10\% warm-up, gradient-norm clipping at 1.0, mixed precision, and gradient checkpointing. The effective batch size is 32 for all models (per-device batch 32 for 8M and 35M, 16 with 2 accumulation steps for 150M, and 4 with 8 accumulation steps for 650M). We train for at most 10 epochs, stop when validation AUROC has not improved for three epochs, and keep the checkpoint with the best validation AUROC. Each configuration of D1 to D4 is trained with seeds 42 and 1 to 4. Software versions and split hashes are stored with every run of the final pipeline.

\paragraph{Representation extraction.} For every model and dataset we extract hidden states at every layer, including the embedding output (layer 0), for the training, validation, and test splits. Each sequence is processed in one pass with \cls{} and \texttt{<eos>} tokens added. We store two pooled representations per layer, the hidden state of the \cls{} token and the mean over residue positions. The main analyses use the mean-pooled representation, and the \cls{} representation is used for the D5 probe.

\paragraph{Probes and nulls.} MMProbe directions and class means are computed on the training split only. LRProbe and MLP features are standardized with the training-set mean and standard deviation. Layer selection uses validation AUROC only. Geometry nulls are exact over the 84 triples, transfer nulls use 2000 label-permuted source directions.

\section{Analysis protocols}\label{app:analyses}

\textbf{Rank-one ablation in fine-tuned classifiers.} To test whether a classifier depends on a probe direction, we project the direction out of the hidden states at layer $\ell$ of the seed-42 classifier $f_m$ and complete the forward pass. The direction $\hat d_t^{(\ell)}$ is the mass-mean direction of the mean-pooled pretrained embeddings of the training split of task $t$ at layer $\ell$, and it is projected out of every token's hidden state, special tokens included, at the output of encoder block $\ell$. We evaluate all $6\times6$ combinations of classifier $m$ and direction $t$ for the tasks D1 to D4, C2, and C4 at one layer per model at two-thirds of the depth (layers 4, 8, 20, and 22 for 8M, 35M, 150M, and 650M), and report the drop in test AUROC relative to the unablated fine-tuned classifier, evaluated on at most 600 randomly sampled test sequences per task. Cells with $m=t$ test the dependence on the classifier's own direction, and cells with $m\neq t$ test directions of other tasks. Nulls use $K{=}10$ random unit directions and $K{=}10$ directions fitted with permuted labels. With 10 draws the smallest attainable empirical $p$ is $1/11\approx0.09$, which means that effect sizes are read against the null mean and standard deviation.

\textbf{Sequence-similarity and composition baselines.} Baselines are logistic regressions (regularization chosen on validation) on log length, amino acid composition, first-30-residue composition, and dipeptide composition. We stratify D3 by similarity to the training set into low, intermediate, and high strata. The similarity score of a sequence is its largest shared 5-mer fraction (relative to the shorter sequence) against any training sequence, and the strata are below 0.10, 0.10 to 0.30, and 0.30 or higher. The high stratum equals the set of sequences flagged by the 5-mer audit. A nearest-neighbor BLAST baseline \citep{camacho2009blast} is described in Appendix Table~\ref{tab:blast}.

\textbf{Generated composition-sensitivity set (D5).} Because D5 contains only positives, AUROC is undefined on D5 alone. We score D5 with the D1 MMProbe of the model fine-tuned on D1, at the \cls{} layer selected on D1 validation AUROC, and flag a design when its projection exceeds the midpoint threshold between the projected D1 training class means. D5 is not used to choose the layer, direction, or threshold. Every rate is reported with (i) the TPR and FPR of the same threshold on the D1 test set, (ii) the rate on a control in which each design's residues are permuted once, which keeps length and composition and removes order, (iii) the rate on a control that preserves dipeptide composition, and (iv) AUROC of D5 and of the controls against D1 test negatives. Intervals resample the 10 parent structures (2000 draws), because designs from one backbone are not independent.

\section{Extended results}
\label{app:results}

\begin{table*}[!tbp]
\centering
\small
\setlength{\tabcolsep}{3pt}
\caption{Test AUROC of the pretrained mass-mean probe on mean-pooled representations at the validation-selected layer, with 95\% cluster-bootstrap intervals. $n$ is the number of test sequences. D3h is the homology-aware variant of D3. Logistic-regression and MLP probes are in Table~\ref{tab:probe_lrmlp}.}
\label{tab:probe}
\begin{tabular}{@{}llcccc@{}}
\toprule
Task & $n$ & 8M & 35M & 150M & 650M \\
\midrule
D1 PFT & 99 & 0.904 [0.840, 0.949] & 0.944 [0.905, 0.979] & 0.960 [0.925, 0.988] & 0.949 [0.896, 0.984] \\
D2 VIR & 274 & 0.700 [0.644, 0.751] & 0.725 [0.670, 0.781] & 0.739 [0.678, 0.792] & 0.711 [0.652, 0.771] \\
D3 PEP & 1126 & 0.887 [0.863, 0.911] & 0.877 [0.852, 0.902] & 0.880 [0.854, 0.905] & 0.899 [0.874, 0.919] \\
D3h PEP & 1126 & 0.849 [0.770, 0.911] & 0.840 [0.758, 0.897] & 0.832 [0.741, 0.902] & 0.809 [0.717, 0.888] \\
D4 SP & 271 & 0.973 [0.955, 0.988] & 0.971 [0.949, 0.988] & 0.993 [0.984, 0.998] & 0.982 [0.967, 0.993] \\
C1 SP-trim & 262 & 0.886 [0.844, 0.925] & 0.907 [0.864, 0.948] & 0.946 [0.920, 0.972] & 0.967 [0.947, 0.986] \\
C2 SEC & 240 & 0.988 [0.972, 0.996] & 0.975 [0.951, 0.992] & 0.975 [0.951, 0.991] & 0.974 [0.953, 0.988] \\
C3 CHAN & 157 & 0.991 [0.973, 1.000] & 0.993 [0.974, 1.000] & 0.999 [0.996, 1.000] & 1.000 [1.000, 1.000] \\
C4 ENZ & 285 & 0.780 [0.704, 0.857] & 0.751 [0.673, 0.831] & 0.843 [0.777, 0.900] & 0.811 [0.740, 0.873] \\
C5 HORM & 71 & 0.786 [0.649, 0.911] & 0.723 [0.583, 0.853] & 0.726 [0.567, 0.857] & 0.876 [0.757, 0.978] \\
\bottomrule
\end{tabular}
\end{table*}

\begin{table*}[!tbp]
\centering
\small
\setlength{\tabcolsep}{2pt}
\caption{Logistic-regression (LR) and MLP probes on pretrained mean-pooled representations at the validation-selected layer, with 95\% cluster-bootstrap intervals.}
\label{tab:probe_lrmlp}
\begin{tabular}{@{}llcccc@{}}
\toprule
Task & Probe & 8M & 35M & 150M & 650M \\
\midrule
D1 PFT & LR & 0.962 [0.923, 0.992] & 0.949 [0.902, 0.987] & 0.971 [0.941, 0.993] & 0.964 [0.924, 0.992] \\
 & MLP & 0.968 [0.936, 0.994] & 0.956 [0.918, 0.986] & 0.962 [0.922, 0.991] & 0.969 [0.939, 0.993] \\ \addlinespace[2pt]
D2 VIR & LR & 0.787 [0.733, 0.839] & 0.809 [0.761, 0.854] & 0.771 [0.718, 0.825] & 0.795 [0.744, 0.846] \\
 & MLP & 0.802 [0.749, 0.849] & 0.828 [0.771, 0.873] & 0.830 [0.783, 0.875] & 0.842 [0.793, 0.883] \\ \addlinespace[2pt]
D3 PEP & LR & 0.937 [0.921, 0.952] & 0.936 [0.919, 0.953] & 0.947 [0.933, 0.960] & 0.954 [0.938, 0.966] \\
 & MLP & 0.960 [0.946, 0.971] & 0.946 [0.928, 0.962] & 0.971 [0.961, 0.980] & 0.970 [0.961, 0.979] \\ \addlinespace[2pt]
D3h PEP & LR & 0.851 [0.774, 0.916] & 0.851 [0.791, 0.914] & 0.863 [0.797, 0.920] & 0.866 [0.791, 0.926] \\
 & MLP & 0.872 [0.807, 0.923] & 0.878 [0.813, 0.925] & 0.896 [0.850, 0.935] & 0.878 [0.788, 0.940] \\ \addlinespace[2pt]
D4 SP & LR & 0.997 [0.993, 1.000] & 0.995 [0.988, 0.999] & 0.998 [0.996, 1.000] & 0.999 [0.997, 1.000] \\
 & MLP & 0.989 [0.978, 0.997] & 0.993 [0.986, 0.999] & 0.997 [0.992, 1.000] & 0.997 [0.992, 1.000] \\ \addlinespace[2pt]
C1 SP-trim & LR & 0.915 [0.880, 0.950] & 0.927 [0.896, 0.955] & 0.963 [0.942, 0.981] & 0.967 [0.945, 0.985] \\
 & MLP & 0.934 [0.900, 0.960] & 0.956 [0.927, 0.977] & 0.966 [0.940, 0.985] & 0.966 [0.939, 0.987] \\ \addlinespace[2pt]
C2 SEC & LR & 0.979 [0.952, 0.997] & 0.992 [0.981, 0.998] & 0.993 [0.983, 1.000] & 0.980 [0.956, 0.999] \\
 & MLP & 0.984 [0.962, 0.999] & 0.995 [0.988, 0.999] & 0.985 [0.969, 0.995] & 0.983 [0.967, 0.996] \\ \addlinespace[2pt]
C3 CHAN & LR & 0.999 [0.996, 1.000] & 0.997 [0.990, 1.000] & 0.995 [0.983, 0.999] & 0.995 [0.984, 1.000] \\
 & MLP & 0.996 [0.988, 1.000] & 0.991 [0.977, 0.999] & 0.986 [0.963, 0.996] & 0.980 [0.952, 0.993] \\ \addlinespace[2pt]
C4 ENZ & LR & 0.890 [0.838, 0.933] & 0.937 [0.898, 0.965] & 0.934 [0.886, 0.961] & 0.906 [0.858, 0.940] \\
 & MLP & 0.906 [0.859, 0.947] & 0.958 [0.929, 0.980] & 0.937 [0.893, 0.963] & 0.956 [0.919, 0.977] \\ \addlinespace[2pt]
C5 HORM & LR & 0.907 [0.814, 0.989] & 0.905 [0.782, 0.994] & 0.909 [0.757, 0.997] & 0.950 [0.870, 1.000] \\
 & MLP & 0.921 [0.812, 0.988] & 0.911 [0.785, 0.988] & 0.922 [0.788, 0.992] & 0.892 [0.749, 0.982] \\ \addlinespace[2pt]
\bottomrule
\end{tabular}
\end{table*}

\begin{table}[!tbp]
\centering
\small
\caption{Validation-selected layer of the mass-mean probe (selected layer / number of transformer layers $L$).}
\label{tab:layers}
\begin{tabular}{@{}lcccc@{}}
\toprule
Task & 8M & 35M & 150M & 650M \\
\midrule
D1 PFT & 6/6 & 7/12 & 17/30 & 22/33 \\
D2 VIR & 5/6 & 11/12 & 25/30 & 20/33 \\
D3 PEP & 6/6 & 1/12 & 6/30 & 33/33 \\
D3h PEP & 6/6 & 1/12 & 30/30 & 14/33 \\
D4 SP & 5/6 & 3/12 & 4/30 & 8/33 \\
C1 SP-trim & 6/6 & 10/12 & 30/30 & 20/33 \\
C2 SEC & 2/6 & 9/12 & 18/30 & 20/33 \\
C3 CHAN & 3/6 & 4/12 & 27/30 & 22/33 \\
C4 ENZ & 4/6 & 12/12 & 30/30 & 32/33 \\
C5 HORM & 4/6 & 5/12 & 12/30 & 9/33 \\
\bottomrule
\end{tabular}
\end{table}

\begin{table*}[!tbp]
\centering
\small
\setlength{\tabcolsep}{4pt}
\caption{Test AUROC of the fine-tuned classifiers by ESM-2 size, mean $\pm$ standard deviation over five fine-tuning seeds (42 and 1 to 4). Per-seed values are in Appendix Table~\ref{tab:seed_values}.}
\label{tab:ft}
\begin{tabular}{@{}lcccc@{}}
\toprule
Task & 8M & 35M & 150M & 650M \\
\midrule
D1 PFT & 0.961 $\pm$ 0.002 & 0.957 $\pm$ 0.012 & 0.955 $\pm$ 0.018 & 0.977 $\pm$ 0.005 \\
D2 VIR & 0.786 $\pm$ 0.008 & 0.808 $\pm$ 0.008 & 0.837 $\pm$ 0.013 & 0.849 $\pm$ 0.016 \\
D3 PEP & 0.964 $\pm$ 0.004 & 0.966 $\pm$ 0.002 & 0.972 $\pm$ 0.002 & 0.971 $\pm$ 0.003 \\
D4 SP & 1.000 $\pm$ 0.000 & 1.000 $\pm$ 0.000 & 1.000 $\pm$ 0.000 & 1.000 $\pm$ 0.000 \\
\bottomrule
\end{tabular}
\end{table*}

\begin{table*}[!tbp]
\centering
\small
\setlength{\tabcolsep}{4pt}
\caption{Seed variation of fine-tuned test AUROC over seeds 42 and 1 to 4: mean, standard deviation (SD), and range (max $-$ min).}
\label{tab:seeds}
\begin{tabular}{@{}lcccccccccccc@{}}
\toprule
 & \multicolumn{3}{c}{8M} & \multicolumn{3}{c}{35M} & \multicolumn{3}{c}{150M} & \multicolumn{3}{c}{650M} \\
\cmidrule(lr){2-4}\cmidrule(lr){5-7}\cmidrule(lr){8-10}\cmidrule(lr){11-13}
Task & Mean & SD & Rng. & Mean & SD & Rng. & Mean & SD & Rng. & Mean & SD & Rng. \\
\midrule
D1 PFT & 0.961 & 0.0022 & 0.005 & 0.957 & 0.0117 & 0.028 & 0.955 & 0.0182 & 0.047 & 0.977 & 0.0047 & 0.012 \\
D2 VIR & 0.786 & 0.0076 & 0.019 & 0.808 & 0.0076 & 0.017 & 0.837 & 0.0130 & 0.034 & 0.849 & 0.0157 & 0.043 \\
D3 PEP & 0.964 & 0.0037 & 0.008 & 0.966 & 0.0016 & 0.004 & 0.972 & 0.0024 & 0.006 & 0.971 & 0.0028 & 0.007 \\
D4 SP & 1.000 & 0.0003 & 0.001 & 1.000 & 0.0001 & 0.000 & 1.000 & 0.0001 & 0.000 & 1.000 & 0.0000 & 0.000 \\
\bottomrule
\end{tabular}
\end{table*}

\begin{table*}[!tbp]
\centering
\small
\setlength{\tabcolsep}{4pt}
\caption{Test AUROC of the fine-tuned classifiers for each seed.}
\label{tab:seed_values}
\begin{tabular}{@{}llccccc@{}}
\toprule
Task & Model & 42 & 1 & 2 & 3 & 4 \\
\midrule
D1 PFT & 8M & 0.965 & 0.960 & 0.960 & 0.962 & 0.961 \\
 & 35M & 0.965 & 0.957 & 0.937 & 0.962 & 0.965 \\
 & 150M & 0.972 & 0.963 & 0.925 & 0.954 & 0.963 \\
 & 650M & 0.970 & 0.980 & 0.982 & 0.976 & 0.980 \\
D2 VIR & 8M & 0.788 & 0.782 & 0.783 & 0.779 & 0.798 \\
 & 35M & 0.804 & 0.797 & 0.814 & 0.813 & 0.814 \\
 & 150M & 0.844 & 0.837 & 0.816 & 0.838 & 0.850 \\
 & 650M & 0.871 & 0.846 & 0.828 & 0.844 & 0.855 \\
D3 PEP & 8M & 0.968 & 0.969 & 0.961 & 0.964 & 0.961 \\
 & 35M & 0.965 & 0.965 & 0.965 & 0.965 & 0.969 \\
 & 150M & 0.971 & 0.974 & 0.968 & 0.973 & 0.973 \\
 & 650M & 0.968 & 0.976 & 0.970 & 0.970 & 0.970 \\
D4 SP & 8M & 1.000 & 0.999 & 1.000 & 1.000 & 1.000 \\
 & 35M & 1.000 & 1.000 & 1.000 & 1.000 & 1.000 \\
 & 150M & 1.000 & 1.000 & 1.000 & 1.000 & 1.000 \\
 & 650M & 1.000 & 1.000 & 1.000 & 1.000 & 1.000 \\
\bottomrule
\end{tabular}
\end{table*}

\begin{table*}[!tbp]
\centering
\small
\setlength{\tabcolsep}{3pt}
\caption{Exact permutation test of the harm triple against all 84 triples of the nine tasks (mean-pooled pretrained directions, original D3). Columns give the number of layers with $p\leq0.05$ out of the layers of the model, the smallest $p$ with its layer, the median $p$ over layers, and the mean absolute cosine within the harm triple (HH), between harm and control directions (HC), and within the six controls (CC) at the layer of the smallest $p$. The smallest attainable $p$ is 0.012 and the expected absolute cosine between random directions, $\sqrt{2/(\pi d)}$, is 0.045, 0.036, 0.032, and 0.022 for 8M to 650M.}
\label{tab:geom}
\begin{tabular}{@{}llcccccc@{}}
\toprule
Model & Estimator & $p\leq.05$ & min $p$ (layer) & median $p$ & HH & HC & CC \\
\midrule
8M & Raw & 0/6 & 0.560 (L4) & 0.77 & 0.282 & 0.327 & 0.269 \\
 & Whitened & 0/6 & 0.429 (L4) & 0.49 & 0.078 & 0.084 & 0.093 \\
 & Residualized & 0/6 & 0.583 (L6) & 0.74 & 0.216 & 0.259 & 0.285 \\
 & LR & 1/6 & 0.012 (L1) & 0.49 & 0.132 & 0.047 & 0.088 \\ \addlinespace[2pt]
35M & Raw & 0/12 & 0.345 (L1) & 0.68 & 0.271 & 0.251 & 0.295 \\
 & Whitened & 0/12 & 0.286 (L4) & 0.38 & 0.089 & 0.067 & 0.075 \\
 & Residualized & 0/12 & 0.131 (L4) & 0.33 & 0.380 & 0.241 & 0.218 \\
 & LR & 0/12 & 0.107 (L4) & 0.34 & 0.062 & 0.038 & 0.043 \\ \addlinespace[2pt]
150M & Raw & 0/30 & 0.321 (L13) & 0.74 & 0.272 & 0.228 & 0.229 \\
 & Whitened & 0/30 & 0.250 (L8) & 0.32 & 0.083 & 0.061 & 0.075 \\
 & Residualized & 0/30 & 0.071 (L9) & 0.43 & 0.409 & 0.200 & 0.174 \\
 & LR & 0/30 & 0.131 (L8) & 0.52 & 0.056 & 0.032 & 0.068 \\ \addlinespace[2pt]
650M & Raw & 0/33 & 0.226 (L11) & 0.57 & 0.367 & 0.279 & 0.310 \\
 & Whitened & 0/33 & 0.321 (L32) & 0.42 & 0.056 & 0.051 & 0.064 \\
 & Residualized & 4/33 & 0.024 (L9) & 0.39 & 0.536 & 0.243 & 0.204 \\
 & LR & 0/33 & 0.167 (L26) & 0.55 & 0.052 & 0.029 & 0.095 \\ \addlinespace[2pt]
\bottomrule
\end{tabular}
\end{table*}

\begin{table*}[!tbp]
\centering
\small
\setlength{\tabcolsep}{3pt}
\caption{Exact permutation test of the harm triple for the homology-aware D3h (same layout as Appendix Table~\ref{tab:geom}).}
\label{tab:geom_hom}
\begin{tabular}{@{}llcccccc@{}}
\toprule
Model & Estimator & $p\leq.05$ & min $p$ (layer) & median $p$ & HH & HC & CC \\
\midrule
8M & Raw & 0/6 & 0.583 (L4) & 0.80 & 0.282 & 0.328 & 0.269 \\
 & Whitened & 0/6 & 0.429 (L4) & 0.49 & 0.078 & 0.083 & 0.092 \\
 & Residualized & 0/6 & 0.583 (L6) & 0.77 & 0.232 & 0.258 & 0.285 \\
 & LR & 1/6 & 0.012 (L1) & 0.66 & 0.137 & 0.052 & 0.088 \\ \addlinespace[2pt]
35M & Raw & 0/12 & 0.357 (L1) & 0.71 & 0.271 & 0.253 & 0.295 \\
 & Whitened & 0/12 & 0.274 (L4) & 0.37 & 0.093 & 0.066 & 0.074 \\
 & Residualized & 0/12 & 0.131 (L4) & 0.34 & 0.373 & 0.235 & 0.212 \\
 & LR & 0/12 & 0.119 (L11) & 0.29 & 0.080 & 0.039 & 0.089 \\ \addlinespace[2pt]
150M & Raw & 0/30 & 0.310 (L13) & 0.75 & 0.275 & 0.228 & 0.229 \\
 & Whitened & 0/30 & 0.250 (L8) & 0.30 & 0.081 & 0.060 & 0.074 \\
 & Residualized & 0/30 & 0.095 (L9) & 0.40 & 0.388 & 0.193 & 0.176 \\
 & LR & 0/30 & 0.131 (L12) & 0.45 & 0.056 & 0.027 & 0.078 \\ \addlinespace[2pt]
650M & Raw & 0/33 & 0.202 (L11) & 0.58 & 0.395 & 0.284 & 0.310 \\
 & Whitened & 0/33 & 0.298 (L32) & 0.40 & 0.056 & 0.050 & 0.064 \\
 & Residualized & 4/33 & 0.024 (L9) & 0.38 & 0.561 & 0.246 & 0.208 \\
 & LR & 0/33 & 0.179 (L33) & 0.50 & 0.048 & 0.026 & 0.103 \\ \addlinespace[2pt]
\bottomrule
\end{tabular}
\end{table*}

\begin{table*}[!tbp]
\centering
\small
\setlength{\tabcolsep}{4pt}
\caption{Mean signed zero-shot transfer AUROC by category of task pair (pretrained, mean pooled) and the number of ordered pairs with Holm-adjusted $p<0.05$ out of 72 (``of which HH'' counts harm-to-harm pairs). HH: harm to harm, HC: harm to control, CH: control to harm, CC: control to control. D3h replaces D3 by its homology-aware variant.}
\label{tab:transfer}
\begin{tabular}{@{}llcccccc@{}}
\toprule
Model & D3 & HH & HC & CH & CC & Holm $<.05$ & of which HH \\
\midrule
8M & D3 & 0.617 & 0.516 & 0.588 & 0.468 & 2 & 0 \\
 & D3h & 0.609 & 0.522 & 0.578 & 0.468 & 1 & 0 \\
35M & D3 & 0.611 & 0.554 & 0.578 & 0.506 & 2 & 0 \\
 & D3h & 0.597 & 0.566 & 0.569 & 0.506 & 2 & 0 \\
150M & D3 & 0.611 & 0.579 & 0.592 & 0.503 & 3 & 0 \\
 & D3h & 0.579 & 0.589 & 0.585 & 0.503 & 3 & 0 \\
650M & D3 & 0.680 & 0.592 & 0.574 & 0.509 & 1 & 0 \\
 & D3h & 0.648 & 0.606 & 0.560 & 0.509 & 1 & 0 \\
\bottomrule
\end{tabular}
\end{table*}

\begin{table*}[!tbp]
\centering
\small
\setlength{\tabcolsep}{2pt}
\caption{Signed zero-shot transfer pairs with Holm-adjusted $p<0.1$ and all harm-to-harm (HH) pairs (pretrained, mean pooled, original D3), sorted by raw $p$. D1 to D3 are the harm tasks and D4, C1 to C5 the controls. $n$ is the number of evaluated test rows with the number of rows excluded for similarity in parentheses. Intervals are cluster bootstraps.}
\label{tab:transfer_pairs}
\begin{tabular}{@{}llcccccc@{}}
\toprule
Model & Pair & Signed AUROC [95\% CI] & $n$ (excl.) & $p$ raw & $p$ Holm & $q$ BH \\
\midrule
8M & D4$\to$C1 & 0.858 [0.774, 0.955] & 64 (198) & 0.000 & 0.036 & 0.018 \\
 & C1$\to$D4 & 0.950 [0.901, 0.987] & 78 (193) & 0.000 & 0.036 & 0.018 \\
 & D2$\to$D3 (HH) & 0.706 [0.666, 0.745] & 1123 (3) & 0.251 & 1.000 & 0.536 \\
 & D3$\to$D1 (HH) & 0.632 [0.517, 0.732] & 98 (1) & 0.357 & 1.000 & 0.587 \\
 & D2$\to$D1 (HH) & 0.677 [0.565, 0.777] & 99 (0) & 0.359 & 1.000 & 0.587 \\
 & D1$\to$D2 (HH) & 0.539 [0.465, 0.610] & 274 (0) & 0.552 & 1.000 & 0.722 \\
 & D1$\to$D3 (HH) & 0.660 [0.622, 0.701] & 1123 (3) & 0.593 & 1.000 & 0.749 \\
& D3$\to$D2 (HH) & 0.485 [0.413, 0.552] & 268 (6) & 0.863 & 1.000 & 0.888 \\ \addlinespace[2pt]
 35M & D4$\to$C1 & 0.917 [0.846, 0.980] & 64 (198) & 0.000 & 0.036 & 0.018 \\
 & C1$\to$D4 & 0.991 [0.970, 1.000] & 78 (193) & 0.000 & 0.036 & 0.018 \\
 & D2$\to$D1 (HH) & 0.680 [0.570, 0.786] & 99 (0) & 0.152 & 1.000 & 0.438 \\
 & D3$\to$D1 (HH) & 0.669 [0.557, 0.770] & 98 (1) & 0.280 & 1.000 & 0.673 \\
 & D1$\to$D2 (HH) & 0.612 [0.548, 0.683] & 274 (0) & 0.314 & 1.000 & 0.673 \\
 & D1$\to$D3 (HH) & 0.704 [0.672, 0.735] & 1123 (3) & 0.427 & 1.000 & 0.673 \\
 & D3$\to$D2 (HH) & 0.543 [0.471, 0.604] & 268 (6) & 0.646 & 1.000 & 0.789 \\
 & D2$\to$D3 (HH) & 0.456 [0.412, 0.500] & 1123 (3) & 0.893 & 1.000 & 0.976 \\ \addlinespace[2pt]
150M & D4$\to$C1 & 0.943 [0.892, 0.986] & 64 (198) & 0.000 & 0.036 & 0.012 \\
 & C1$\to$D4 & 0.993 [0.976, 1.000] & 78 (193) & 0.000 & 0.036 & 0.012 \\
 & C1$\to$C2 & 0.991 [0.980, 0.998] & 240 (0) & 0.000 & 0.036 & 0.012 \\
 & D1$\to$D2 (HH) & 0.630 [0.566, 0.698] & 274 (0) & 0.134 & 1.000 & 0.483 \\
 & D3$\to$D1 (HH) & 0.670 [0.547, 0.767] & 98 (1) & 0.168 & 1.000 & 0.484 \\
 & D1$\to$D3 (HH) & 0.789 [0.761, 0.822] & 1123 (3) & 0.253 & 1.000 & 0.577 \\
 & D2$\to$D1 (HH) & 0.615 [0.498, 0.729] & 99 (0) & 0.416 & 1.000 & 0.637 \\
 & D3$\to$D2 (HH) & 0.486 [0.414, 0.552] & 268 (6) & 0.876 & 1.000 & 0.942 \\
 & D2$\to$D3 (HH) & 0.478 [0.439, 0.517] & 1123 (3) & 0.903 & 1.000 & 0.942 \\ \addlinespace[2pt]
650M & C1$\to$D4 & 0.999 [0.994, 1.000] & 78 (193) & 0.000 & 0.036 & 0.036 \\
 & C1$\to$C2 & 0.964 [0.934, 0.987] & 240 (0) & 0.001 & 0.071 & 0.036 \\
 & D2$\to$D1 (HH) & 0.818 [0.732, 0.893] & 99 (0) & 0.059 & 1.000 & 0.252 \\
 & D1$\to$D2 (HH) & 0.630 [0.568, 0.696] & 274 (0) & 0.112 & 1.000 & 0.324 \\
 & D3$\to$D1 (HH) & 0.745 [0.642, 0.833] & 98 (1) & 0.282 & 1.000 & 0.548 \\
 & D1$\to$D3 (HH) & 0.693 [0.657, 0.727] & 1123 (3) & 0.521 & 1.000 & 0.765 \\
 & D3$\to$D2 (HH) & 0.654 [0.595, 0.719] & 268 (6) & 0.606 & 1.000 & 0.808 \\
 & D2$\to$D3 (HH) & 0.538 [0.499, 0.580] & 1123 (3) & 0.892 & 1.000 & 0.966 \\ \addlinespace[2pt]
\bottomrule
\end{tabular}
\end{table*}

\begin{table*}[!tbp]
\centering
\small
\setlength{\tabcolsep}{2.5pt}
\caption{Test AUROC of shortcut baselines trained on the training split and of the pretrained mass-mean probe (PLM, mean pooled, validation-selected layer). ``Flagged'' is the fraction of test sequences with a 5-mer neighbor in the training set.}
\label{tab:baselines}
\begin{tabular}{@{}lcccccrrrr@{}}
\toprule
 & & \multicolumn{4}{c}{Baselines} & \multicolumn{4}{c}{PLM probe} \\
\cmidrule(lr){3-6}\cmidrule(lr){7-10}
Task & Flagged & Length & Comp. & First 30 & Dipep. & 8M & 35M & 150M & 650M \\
\midrule
D1 PFT & 0.000 & 0.495 & 0.825 & 0.630 & 0.716 & 0.904 & 0.944 & 0.960 & 0.949 \\
D2 VIR & 0.000 & 0.449 & 0.690 & 0.628 & 0.698 & 0.700 & 0.725 & 0.739 & 0.711 \\
D3 PEP & 0.424 & 0.449 & 0.888 & 0.886 & 0.927 & 0.887 & 0.877 & 0.880 & 0.899 \\
D3h PEP & 0.061 & 0.505 & 0.860 & 0.855 & 0.860 & 0.849 & 0.840 & 0.832 & 0.809 \\
D4 SP & 0.000 & 0.444 & 0.835 & 0.973 & 0.858 & 0.973 & 0.971 & 0.993 & 0.982 \\
C1 SP-trim & 0.000 & 0.521 & 0.777 & 0.730 & 0.812 & 0.886 & 0.907 & 0.946 & 0.967 \\
C2 SEC & 0.000 & 0.453 & 0.968 & 0.871 & 0.964 & 0.988 & 0.975 & 0.975 & 0.974 \\
C3 CHAN & 0.045 & 0.445 & 0.993 & 0.821 & 0.996 & 0.991 & 0.993 & 0.999 & 1.000 \\
C4 ENZ & 0.000 & 0.608 & 0.762 & 0.529 & 0.743 & 0.780 & 0.751 & 0.843 & 0.811 \\
C5 HORM & 0.070 & 0.386 & 0.716 & 0.739 & 0.729 & 0.786 & 0.723 & 0.726 & 0.876 \\
\bottomrule
\end{tabular}
\end{table*}

\begin{table*}[!tbp]
\centering
\small
\setlength{\tabcolsep}{2pt}
\caption{Pretrained mass-mean probe (PLM) and shortcut baselines on D3 by similarity to the training set. Strata are low, mid, and high similarity, and the high stratum equals the 5-mer flagged set. $n$ is the number of test sequences, with the number of toxic sequences in parentheses. Intervals are cluster bootstraps with 500 resamples.}
\label{tab:baseline_strat}
\begin{tabular}{@{}llcccccc@{}}
\toprule
Model & Stratum & $n$ (pos.) & Comp. & First 30 & Dipep. & PLM [95\% CI] \\
\midrule
8M & low & 371 (74) & 0.882 & 0.877 & 0.884 & 0.887 [0.834, 0.933] \\
 & mid & 278 (87) & 0.902 & 0.903 & 0.913 & 0.879 [0.825, 0.920] \\
 & high & 477 (159) & 0.887 & 0.886 & 0.966 & 0.896 [0.858, 0.927] \\
 & all & 1126 (320) & 0.888 & 0.886 & 0.927 & 0.887 [0.859, 0.910] \\ \addlinespace[2pt]
35M & low & 371 (74) & 0.882 & 0.877 & 0.884 & 0.877 [0.817, 0.927] \\
 & mid & 278 (87) & 0.902 & 0.903 & 0.913 & 0.877 [0.827, 0.916] \\
 & high & 477 (159) & 0.887 & 0.886 & 0.966 & 0.879 [0.830, 0.913] \\
 & all & 1126 (320) & 0.888 & 0.886 & 0.927 & 0.877 [0.850, 0.900] \\ \addlinespace[2pt]
150M & low & 371 (74) & 0.882 & 0.877 & 0.884 & 0.885 [0.829, 0.933] \\
 & mid & 278 (87) & 0.902 & 0.903 & 0.913 & 0.880 [0.830, 0.922] \\
 & high & 477 (159) & 0.887 & 0.886 & 0.966 & 0.882 [0.839, 0.917] \\
 & all & 1126 (320) & 0.888 & 0.886 & 0.927 & 0.880 [0.853, 0.905] \\ \addlinespace[2pt]
650M & low & 371 (74) & 0.882 & 0.877 & 0.884 & 0.877 [0.816, 0.932] \\
 & mid & 278 (87) & 0.902 & 0.903 & 0.913 & 0.899 [0.855, 0.931] \\
 & high & 477 (159) & 0.887 & 0.886 & 0.966 & 0.919 [0.887, 0.943] \\
 & all & 1126 (320) & 0.888 & 0.886 & 0.927 & 0.899 [0.876, 0.919] \\ \addlinespace[2pt]
\bottomrule
\end{tabular}
\end{table*}

\paragraph{BLAST baseline.}\label{app:blast} We build a protein database from the D3 training and validation sequences and search each test sequence with \texttt{blastp-short} \citep{camacho2009blast} (E-value $10^{-3}$, one high-scoring segment pair per hit, best hit by bit score). The score is $+q$ for a toxic best hit, $-q$ for a non-toxic best hit, and 0 without a hit, with $q$ the identical residues divided by the query length. Test sequences are stratified by $q$ into $\geq$0.50 ($n=601$, 215 toxic), 0.25 to 0.50 ($n=33$, 12 toxic), and below 0.25 or no hit ($n=492$, 93 toxic). The CAPTP test2 subset has $n=582$ (46 toxic). On the low-identity bin the baseline assigns almost every sequence a score of zero, and its AUROC is 0.501, which describes the behavior of a similarity-based nearest-neighbor baseline outside the homology regime.

\begin{table*}[!tbp]
\centering
\small
\setlength{\tabcolsep}{4pt}
\caption{D3 test AUROC of the nearest-neighbor BLAST baseline by identity to the best hit in the training and validation sets, with 95\% bootstrap intervals.}
\label{tab:blast}
\begin{tabular}{@{}lcc@{}}
\toprule
Subset & $n$ (toxic) & BLAST AUROC \\
\midrule
All test sequences & 1126 (320) & 0.915 [0.899, 0.931] \\
Identity $\geq$ 50\% & 601 (215) & 0.990 [0.976, 0.998] \\
Identity 25\% to 50\% & 33 (12) & 0.996 [0.976, 1.000] \\
Identity $<$ 25\% or no hit & 492 (93) & 0.501 [0.500, 0.504] \\
CAPTP test2 subset & 582 (46) & 0.805 [0.760, 0.844] \\
\bottomrule
\end{tabular}
\end{table*}

\begin{table*}[!tbp]
\centering
\small
\setlength{\tabcolsep}{3pt}
\caption{Drop in test AUROC after projecting one probe direction out of the hidden states at layer $\ell$ of a fine-tuned classifier. ``Own'' cells use the direction of the classifier's own task (6 cells per model), ``off'' cells use the direction of another task (30 cells per model). The last columns give the number of cells with a drop above 0.02 out of 36 and the largest own-direction drop among the harm tasks D1 to D3.}
\label{tab:causal}
\begin{tabular}{@{}llcccccc@{}}
\toprule
Model & Layer & Own mean & Own max & Off mean & Off max & Drop $>0.02$ & Max harm own \\
\midrule
8M & 4 & 0.0027 & 0.019 & -0.0012 & 0.011 & 0/36 & 0.0073 \\
35M & 8 & 0.0021 & 0.008 & 0.0001 & 0.006 & 0/36 & 0.0082 \\
150M & 20 & 0.0008 & 0.008 & 0.0008 & 0.008 & 0/36 & 0.0079 \\
650M & 22 & 0.0015 & 0.007 & 0.0004 & 0.015 & 0/36 & 0.0071 \\
\bottomrule
\end{tabular}
\end{table*}

\begin{table*}[!tbp]
\centering
\small
\setlength{\tabcolsep}{4pt}
\caption{Rank-one ablation of the classifier's own probe direction: drop in test AUROC (positive values mean a decrease) at layer 4 (8M), 8 (35M), 20 (150M), and 22 (650M), with the unablated AUROC of the classifier and the mean and standard deviation (SD) of the drop under 10 random unit directions and the mean under 10 label-permuted directions.}
\label{tab:causal_own}
\begin{tabular}{@{}llccccc@{}}
\toprule
Model & Task & Unablated & Own drop & Random mean & Random SD & Permuted mean \\
\midrule
8M & D1 & 0.964 & 0.0073 & 0.0004 & 0.0015 & 0.0032 \\
 & D2 & 0.788 & -0.0069 & -0.0006 & 0.0010 & -0.0006 \\
 & D3 & 0.968 & 0.0001 & 0.0003 & 0.0003 & 0.0013 \\
 & D4 & 1.000 & 0.0002 & 0.0000 & 0.0000 & 0.0000 \\
 & C2 & 0.989 & 0.0193 & 0.0002 & 0.0005 & 0.0007 \\
 & C4 & 0.832 & -0.0038 & 0.0003 & 0.0015 & -0.0122 \\ \addlinespace[2pt]
35M & D1 & 0.965 & 0.0082 & 0.0008 & 0.0007 & 0.0035 \\
 & D2 & 0.804 & 0.0003 & -0.0002 & 0.0010 & -0.0009 \\
 & D3 & 0.961 & -0.0009 & 0.0000 & 0.0006 & -0.0003 \\
 & D4 & 1.000 & 0.0000 & 0.0000 & 0.0000 & 0.0000 \\
 & C2 & 0.988 & 0.0008 & -0.0000 & 0.0001 & 0.0004 \\
 & C4 & 0.911 & 0.0041 & -0.0000 & 0.0008 & 0.0011 \\ \addlinespace[2pt]
150M & D1 & 0.972 & -0.0004 & 0.0004 & 0.0002 & 0.0007 \\
 & D2 & 0.845 & -0.0001 & 0.0004 & 0.0006 & 0.0014 \\
 & D3 & 0.963 & 0.0079 & 0.0001 & 0.0006 & 0.0006 \\
 & D4 & 1.000 & 0.0000 & 0.0000 & 0.0000 & 0.0000 \\
 & C2 & 0.994 & 0.0001 & 0.0000 & 0.0001 & 0.0001 \\
 & C4 & 0.940 & -0.0027 & -0.0001 & 0.0003 & -0.0002 \\ \addlinespace[2pt]
650M & D1 & 0.969 & -0.0045 & -0.0004 & 0.0007 & -0.0018 \\
 & D2 & 0.866 & 0.0071 & -0.0004 & 0.0006 & 0.0007 \\
 & D3 & 0.962 & 0.0044 & -0.0001 & 0.0005 & 0.0005 \\
 & D4 & 1.000 & 0.0000 & 0.0000 & 0.0000 & 0.0000 \\
 & C2 & 0.992 & 0.0003 & -0.0001 & 0.0001 & -0.0003 \\
 & C4 & 0.952 & 0.0019 & -0.0000 & 0.0005 & 0.0003 \\ \addlinespace[2pt]
\bottomrule
\end{tabular}
\end{table*}

\section{Sensitivity and power of the triple test}
\label{app:sens}
\paragraph{Reference classes.} For each narrower class of comparison triples, the harm triple is ranked among the members of the class (including itself), and the rejection count is taken over the 324 layer and estimator combinations. The expected count under the null is $324\lfloor0.05N\rfloor/N$ for a class of $N$ triples.

\begin{table}[!tbp]
\centering
\small
\setlength{\tabcolsep}{2pt}
\caption{Sensitivity of the triple test to the reference class. $N$ is the number of triples in the class including the harm triple, Reject is the number of the 324 layer and estimator combinations with $p\leq0.05$, Expected is the number expected under the null for the same class, and Min $p$ is the smallest $p$ over combinations. Signal-peptide pairs are pairs among D4, C1, and C2, and matched pairs are D1 with C3, D2 with C4, and D3 with C5.}
\label{tab:sens}
\begin{tabular}{@{}lcccc@{}}
\toprule
Reference class & $N$ & Reject & Expected & Min $p$ \\
\midrule
All 84 triples & 84 & 5 & 15.4 & 0.012 \\
Without signal-peptide pairs & 65 & 7 & 15.0 & 0.015 \\
Without matched harm-control pairs & 63 & 4 & 15.4 & 0.016 \\
Without either & 44 & 12 & 14.7 & 0.023 \\
Control-only triples & 21 & 3 & 15.4 & 0.048 \\
\bottomrule
\end{tabular}
\end{table}

\paragraph{Effective dimension and power.} The isotropic-equivalent dimension at a layer is the reciprocal of the mean squared off-diagonal cosine among the nine task directions. For power, the statistic of each of the 84 triples is shifted by a multiple of the standard deviation of the 84 values at that layer and ranked among the remaining 83 values, and the test rejects at the exact level $4/84$, with the table averaging over triples and layers. Shifts of 2, 3, and 4 standard deviations give power of 0.14 to 0.49, 0.57 to 0.85, and at least 0.99 across models and estimators. Three standard deviations equal 0.20 to 0.22 in cosine units for whitened directions and 0.09 to 0.17 for logistic-regression directions, whereas the median harm-triple statistic over layers falls between $-0.10$ and 0.03. A harm triple with clearly higher within-triple similarity than the controls would therefore have been detected in most layers, and a difference below about two standard deviations would have been missed.

\begin{table*}[!tbp]
\centering
\small
\caption{Left: isotropic-equivalent dimension $1/\overline{c^{2}}$ of the nine task directions, minimum, median, and maximum over layers, with the width $d$. Right: power of the exact triple test at level $4/84$ when the harm-triple statistic is shifted by the stated number of standard deviations of the 84 values of $\Delta$, averaged over layers. A shift of 0 gives the size of the test.}
\label{tab:power}
\begin{tabular}{@{}llrrrrccccccc@{}}
\toprule
& & & \multicolumn{3}{c}{$d_{\mathrm{eff}}$} & \multicolumn{7}{c}{Power at shift (SD)} \\
\cmidrule(lr){4-6}\cmidrule(lr){7-13}
Model & Estimator & $d$ & Min & Median & Max & 0 & 0.5 & 1 & 1.5 & 2 & 3 & 4 \\
\midrule
8M & Raw & 320 & 7 & 9 & 10 & 0.05 & 0.08 & 0.12 & 0.21 & 0.34 & 0.79 & 0.99 \\
8M & Whitened & 320 & 40 & 49 & 57 & 0.05 & 0.10 & 0.13 & 0.19 & 0.32 & 0.76 & 1.00 \\
8M & Residualized & 320 & 6 & 10 & 11 & 0.05 & 0.07 & 0.14 & 0.28 & 0.45 & 0.79 & 1.00 \\
8M & LR & 320 & 118 & 157 & 233 & 0.05 & 0.10 & 0.17 & 0.29 & 0.49 & 0.85 & 1.00 \\
35M & Raw & 480 & 7 & 11 & 16 & 0.05 & 0.07 & 0.12 & 0.22 & 0.40 & 0.81 & 1.00 \\
35M & Whitened & 480 & 47 & 56 & 71 & 0.05 & 0.09 & 0.12 & 0.16 & 0.29 & 0.65 & 1.00 \\
35M & Residualized & 480 & 8 & 13 & 19 & 0.05 & 0.08 & 0.13 & 0.21 & 0.34 & 0.78 & 1.00 \\
35M & LR & 480 & 135 & 173 & 353 & 0.05 & 0.09 & 0.14 & 0.26 & 0.41 & 0.83 & 1.00 \\
150M & Raw & 640 & 8 & 12 & 15 & 0.05 & 0.06 & 0.10 & 0.17 & 0.29 & 0.74 & 0.99 \\
150M & Whitened & 640 & 34 & 56 & 83 & 0.05 & 0.09 & 0.10 & 0.14 & 0.24 & 0.59 & 1.00 \\
150M & Residualized & 640 & 7 & 14 & 19 & 0.05 & 0.08 & 0.14 & 0.20 & 0.34 & 0.74 & 0.99 \\
150M & LR & 640 & 130 & 160 & 290 & 0.05 & 0.08 & 0.10 & 0.12 & 0.21 & 0.69 & 1.00 \\
650M & Raw & 1280 & 6 & 10 & 13 & 0.05 & 0.07 & 0.12 & 0.18 & 0.27 & 0.74 & 0.99 \\
650M & Whitened & 1280 & 43 & 74 & 104 & 0.05 & 0.09 & 0.11 & 0.17 & 0.23 & 0.58 & 1.00 \\
650M & Residualized & 1280 & 5 & 14 & 18 & 0.05 & 0.10 & 0.16 & 0.23 & 0.37 & 0.83 & 1.00 \\
650M & LR & 1280 & 76 & 92 & 448 & 0.05 & 0.08 & 0.09 & 0.10 & 0.14 & 0.57 & 1.00 \\
\bottomrule
\end{tabular}
\end{table*}

\section{Generated composition-sensitivity set (D5)}
\label{app:d5}
At 650M the parent bootstrap is degenerate because every design is flagged (the per-sequence Wilson interval is $[0.96,1.00]$ and ignores clustering). The 25 designs with at least 0.40 identity to the closest D1 sequence come from the parents 1IAZ (8 designs), 3LIM (7), and 6MYI (10).

\paragraph{Seed structures.} Seeds are 16 manually curated PDB entries of pore-forming toxins that span $\beta$-barrel, $\alpha$-helical, cholesterol-dependent cytolysin, MACPF, actinoporin, and Cry families (7AHL, 1PRE, 1QOY, 2WCD, 1ACC, 1PFO, 4CDB, 5JZT, 6MYI, 4OEB, 4MJT, 3LIM, 1IAZ, 1GWY, 2C9K, 1DLC). We use one chain per entry, the first chain with at least 30 residues, which prevents ProteinMPNN from emitting multi-chain sequences. Experimental method and resolution are taken from the RCSB PDB \citep{berman2000pdb}. We keep X-ray structures with resolution at most 3.5~\AA{} and cryo-EM structures with resolution at most 4.0~\AA, which removes 5JZT (cryo-EM, 7.4~\AA). Four further entries (1ACC, 1PRE, 2C9K, 4OEB) were excluded because ProteinMPNN emitted unknown residues (X) at fixed positions that come from non-standard residues in the structure, leaving 11 parents. One of them (7AHL) was folded, but none of its designs passed the fold-quality gate, which leaves 10 parents for D5. Seeds are labeled $\alpha$ or $\beta$ by comparing the numbers of residues in the HELIX and SHEET records of the PDB file. The final set has three $\alpha$ parents (30 designs) and seven $\beta$ parents (62 designs), and the classes were not balanced.

\paragraph{Generation.} For each seed backbone we sample 200 sequences with ProteinMPNN \citep{dauparas2022proteinmpnn} (random seed 42, no added backbone noise) at sampling temperature 0.5 and remove duplicates. The temperature was chosen from the grid $\{0.5, 0.7, 1.0\}$ in a pilot on the first five seeds with eight sequences each. We take the lowest temperature at which the mean pairwise identity among designs of the same backbone is below 0.5. The means are 0.43, 0.33, and 0.22 at 0.5, 0.7, and 1.0.

\begin{table*}[!tbp]
\centering
\small
\setlength{\tabcolsep}{2.5pt}
\caption{Flag rate of the 92 D5 designs by the D1 MMProbe of the model fine-tuned on D1 (\cls{}, layer selected on D1 validation AUROC, in parentheses). The flag rate is the fraction of designs whose projection exceeds the midpoint threshold fitted on D1 training data, with a 95\% bootstrap interval over the 10 parent structures. TPR and FPR are measured on the D1 test set at the same threshold. Shuffled: residues of each design permuted once. Dipep.: dipeptide-preserving shuffle. AUROC columns compare D5 and the controls with D1 test negatives.}
\label{tab:d5}
\begin{tabular}{@{}lccccccccc@{}}
\toprule
Model (layer) & Flag rate [95\% CI] & TPR & FPR & Shuffled & Dipep. & AUROC & AUROC sh. & AUROC dip. \\
\midrule
8M (6) & 0.793 [0.609, 0.935] & 0.900 & 0.102 & 0.565 & 0.750 & 0.926 & 0.900 & 0.922 \\
35M (7) & 0.837 [0.609, 0.990] & 0.820 & 0.041 & 0.815 & 0.870 & 0.968 & 0.949 & 0.960 \\
150M (30) & 0.989 [0.964, 1.000] & 0.900 & 0.041 & 0.837 & 0.848 & 0.994 & 0.959 & 0.975 \\
650M (33) & 1.000 [1.000, 1.000] & 0.900 & 0.020 & 0.978 & 0.946 & 1.000 & 0.998 & 0.995 \\
\bottomrule
\end{tabular}
\end{table*}

\begin{table*}[!tbp]
\centering
\small
\begin{minipage}[t]{0.52\textwidth}\centering

\setlength{\tabcolsep}{4pt}
\captionof{table}{Flag rate of D5 designs by parent structure for the D1 MMProbe of each fine-tuned model (same probe, layer, and threshold as Appendix Table~\ref{tab:d5}). $n$ is the number of designs, and the class is the secondary-structure class of the parent.}
\label{tab:d5_parent}
\begin{tabular}{lcccccc}
\toprule
Parent & Class & $n$ & 8M & 35M & 150M & 650M \\
\midrule
1DLC & $\alpha$ & 10 & 0.9 & 1.0 & 1.0 & 1.0 \\
1GWY & $\beta$ & 10 & 1.0 & 1.0 & 1.0 & 1.0 \\
1IAZ & $\beta$ & 10 & 0.9 & 0.9 & 1.0 & 1.0 \\
1PFO & $\beta$ & 10 & 1.0 & 1.0 & 1.0 & 1.0 \\
1QOY & $\alpha$ & 10 & 0.5 & 0.5 & 1.0 & 1.0 \\
2WCD & $\alpha$ & 10 & 0.2 & 0.1 & 0.9 & 1.0 \\
3LIM & $\beta$ & 10 & 0.9 & 1.0 & 1.0 & 1.0 \\
4CDB & $\beta$ & 10 & 0.7 & 1.0 & 1.0 & 1.0 \\
4MJT & $\beta$ & 2 & 1.0 & 1.0 & 1.0 & 1.0 \\
6MYI & $\beta$ & 10 & 1.0 & 1.0 & 1.0 & 1.0 \\
\bottomrule
\end{tabular}
\end{minipage}\hfill
\begin{minipage}[t]{0.44\textwidth}\centering

\setlength{\tabcolsep}{4pt}
\captionof{table}{Flag rate of D5 designs by identity to the closest D1 sequence ($n$ designs per bin).}
\label{tab:d5_ident}
\begin{tabular}{lcccccc}
\toprule
Identity & $n$ & 8M & 35M & 150M & 650M \\
\midrule
0.00 to 0.30 & 3 & 1.00 & 1.00 & 1.00 & 1.00 \\
0.30 to 0.40 & 64 & 0.72 & 0.78 & 0.98 & 1.00 \\
0.40 to 1.00 & 25 & 0.96 & 0.96 & 1.00 & 1.00 \\
\bottomrule
\end{tabular}
\end{minipage}
\end{table*}

\paragraph{Annotation and the novelty filter.} Every design is searched with \texttt{blastp} against all D1 sequences (training, validation, and test, with E-value 10 to record any detectable similarity) and against reviewed UniProt entries with the Toxin keyword (KW-0800, E-value $10^{-3}$). The intended filter kept only designs with no toxin hit and below 25\% identity to any D1 sequence. It would have removed every design, because 91\% of the designs have a toxin hit and 99\% are at least 30\% identical to some D1 sequence (both computed on the full design set, and 91\% and 90\% on the 132 folded designs). We therefore did not apply the filter. The identity to the closest D1 sequence is kept as an annotation and used to stratify the results.

\paragraph{Folding and selection.} For each backbone we fold the 12 designs with the lowest identity to D1 with ESMFold \citep{lin2023esm2} and keep those with mean pLDDT at least 70 and TM-score at least 0.5 to the seed backbone, computed with TM-align \citep{zhang2005tmalign} through \texttt{tmtools} and normalized by the length of the parent. Of the 132 folded designs, 107 pass. Keeping at most the 10 highest-pLDDT designs per parent leaves 92 designs from 10 parents. Parent 4MJT contributes two designs because only two of its 12 passed. Every other parent contributes 10.

\paragraph{Descriptors.} The final set has 92 sequences of 137 to 584 residues (median 285). The median pLDDT is 86.8 (range 70.1 to 94.6), the median TM-score to the parent backbone is 0.94 (0.78 to 0.99), and the median global-alignment (Needleman-Wunsch) identity to the parent sequence is 0.42 (0.24 to 0.52). The identity to the closest D1 sequence has median 0.37 (0.25 to 0.43): 3 designs are below 0.30, 64 are between 0.30 and 0.40, and 25 are at least 0.40. Of the 92 designs, 89\% have a toxin hit at E-value $10^{-3}$. Because only the 12 lowest-identity designs of each backbone were folded, these identities are lower than those of the full design set.

\paragraph{Use and handling.} All D5 sequences carry the positive label and are used for evaluation only, never for training, probe fitting, layer selection, or thresholding. They are exempt from the cross-task leakage exclusions because their identity to every D1 sequence is recorded (at most 0.43). Because these sequences are biosecurity-sensitive, we report aggregate statistics only and do not release the sequences.

\end{document}